\documentclass{article}
\IfFileExists{microtype.sty}{\usepackage{microtype}}{}\usepackage{graphicx,booktabs}
\IfFileExists{xurl.sty}{\usepackage{xurl}}{}\usepackage{hyperref}

\usepackage[accepted]{icml2025}
\usepackage{amsmath,amssymb,amsthm}
\usepackage{iftex}
\ifXeTeX\usepackage{fontspec}\fi
\newtheorem{theorem}{Theorem}
\newtheorem{lemma}{Lemma}
\newtheorem{corollary}{Corollary}
\newtheorem{proposition}{Proposition}
\theoremstyle{definition}
\newtheorem{definition}{Definition}
\newtheorem{assumption}{Assumption}
\newcommand{\E}{\mathbb E}
\newcommand{\R}{\mathbb R}
\newcommand{\F}{\mathcal F}
\newcommand{\Var}{\operatorname{Var}}
\newcommand{\clip}{\operatorname{clip}}
\newcommand{\row}{\operatorname{row}}
\newcommand{\col}{\operatorname{col}}
\newcommand{\av}{\operatorname{avg}}
\newcommand{\ip}[2]{\langle #1,#2\rangle}
\newcommand{\norm}[1]{\lVert#1\rVert}
\newcommand{\recon}{\mathcal C}
\newcommand{\hist}{\mathcal H}
\newcommand{\EE}{\mathcal E}

\icmltitlerunning{Marc: Compressing Residuals While Preserving Weighted Residual Energy}

\makeatletter\g@addto@macro\UrlBreaks{\do\a\do\b\do\c\do\d\do\e\do\f\do\0\do\1\do\2\do\3\do\4\do\5\do\6\do\7\do\8\do\9}\makeatother

\makeatletter
\renewcommand{\Notice@String}{Preprint.}

\makeatother
\begin{document}
\twocolumn[
\icmltitle{Marc: Compressing Residuals While Preserving Weighted Residual Energy}
\begin{icmlauthorlist}
\icmlauthor{Kai Hu}{bisu}
\icmlauthor{Syed Sadaqat Ali Shah}{bisu}
\icmlauthor{Hua Huang}{cqupt}
\end{icmlauthorlist}
\icmlaffiliation{bisu}{Beijing International Studies University}
\icmlaffiliation{cqupt}{Chongqing University of Posts and Telecommunications}
\icmlcorrespondingauthor{Kai Hu}{2025110321@stu.bisu.edu.cn}
\icmlcorrespondingauthor{Syed Sadaqat Ali Shah}{shah@bisu.edu.cn}
\icmlcorrespondingauthor{Hua Huang}{S251101018@std.cqupt.edu.cn}
\icmlkeywords{Adaptive optimization, optimizer memory, residual compression}
\vskip 0.2in
]
\printAffiliationsAndNotice{}
\begin{abstract}
AdamW stores full-resolution first and second moments for every parameter, creating a major memory bottleneck at scale. Factorized optimizers shrink this footprint by compressing the entire second moment, but discard fine-grained coordinatewise scale information. Building on the common-decay decomposition of the second moment into squared momentum and accumulated prediction-error variance, retaining dense momentum and factoring only this residual error requires just $mn+m+n$ state entries for an $m\times n$ matrix. We further prove that a weighted residual energy is uniquely determined by row and column means if and only if its weights are additive across axes. This yields \textbf{Marc} (\textbf{M}arginally \textbf{a}dditive \textbf{r}esidual \textbf{c}orrection), which pairs a dense historical direction with a clipped innovation scaled by an additive squared gain whose historical energy budget is provably bounded. Across Pythia-1B continued pretraining, 550M and 225M WSD language pretraining, 8-task downstream benchmarks, and Vision Transformers (ViT-S/16 and ViT-S/4), Marc matches or outperforms AdamW at half the optimizer state while running $2.18\times$--$2.49\times$ faster per optimizer step in single-pass Triton execution, and its mechanism transfers effectively to Adam-mini, Adafactor, and Muon.
\end{abstract}
\section{Introduction}

Adaptive optimizers such as Adam and AdamW remain the default choice for training large neural networks \citep{adam,adamw}. By maintaining a first moment for update direction and a second moment for coordinatewise scaling, they achieve broad robustness across architectures, but at a steep memory cost: two persistent FP32 moments consume eight bytes per parameter (8\,GB per billion parameters) before weights, gradients, or activations.

Existing memory-saving methods trade off this cost differently. Adafactor factors each second-moment matrix into row and column means ($m+n$ entries instead of $mn$) \citep{shazeer18a}; Lion drops second moments entirely \citep{lion}; quantization \citep{eight} and CPU offloading \citep{ren2021zerooffload} reduce precision or move states off-device. However, factoring the full second moment forces entries with similar row and column averages to share the same scale, erasing persistent coordinate differences.

\begin{figure}[!ht]
\centering
\setlength{\unitlength}{1pt}
\begin{picture}(205,42)
\put(4,12){\colorbox{blue!16}{\makebox(54,20){$M$}}}
\put(76,21){$+$}
\put(98,10){\colorbox{teal!24}{\makebox(6,24){$r$}}}
\put(124,21){$+$}
\put(143,19){\colorbox{teal!24}{\makebox(49,6){$c$}}}
\put(4,0){\makebox(60,9){$m\times n$}}
\put(84,0){\makebox(40,9){$m\times1$}}
\put(143,0){\makebox(54,9){$1\times n$}}
\end{picture}
\caption{Marc stores dense momentum $M$ and two residual margin vectors $r,c$, requiring $mn+m+n$ entries per matrix.}\label{fig:state}
\end{figure}
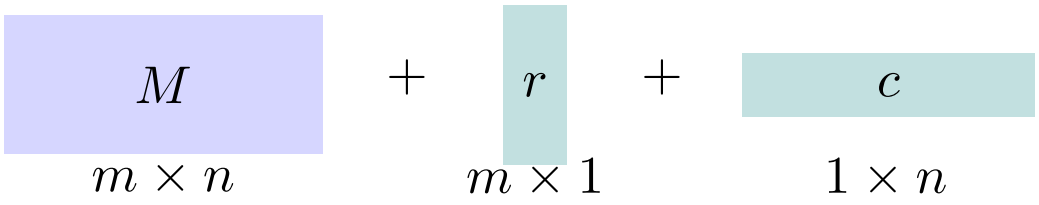

Our starting point builds on the common-decay decomposition of \citet[Appendix Eq.~(17)]{zhou2026hiddenratio}: when the first and second moments share a decay rate, the second moment splits identically into squared momentum plus an exponentially weighted variance of prediction errors---the squared discrepancy between each gradient and the prior momentum (Theorem~\ref{thm:decomp}). Keeping dense momentum and factoring only this residual requires $mn+m+n$ entries per matrix (Figure~\ref{fig:state}) while preserving persistent coordinate magnitudes at full resolution.

Compressing the residual to its row and column means raises a second question: how should we scale the fresh gradient innovation without losing control of its variance? Because distinct residual matrices can share identical margins, an arbitrary coordinatewise gain can pass unobservable amounts of historical residual energy. We prove that a weighted residual energy is uniquely determined by row and column means if and only if the weights decompose additively into a row term and a column term (Theorem~\ref{thm:margins}). Using an additive squared gain guarantees an exact, uniformly bounded historical energy budget before clipping.

Together, these ideas define \textbf{Marc} (\textbf{M}arginally \textbf{a}dditive \textbf{r}esidual \textbf{c}orrection), which combines a dense historical direction with a clipped innovation channel and fuses all reductions into a single Triton pass that runs faster per optimizer step than fused AdamW at 550M and 1B scales.

\subsection{Contributions}
\begin{itemize}\setlength{\itemsep}{1pt}\setlength{\parskip}{0pt}
\item \textbf{Residual scale compression.} Building on the common-decay decomposition of \citet{zhou2026hiddenratio}, we derive the sharp unequal-decay coefficient and show empirically that factoring residuals lowers scale reconstruction error across Transformer layers.
\item \textbf{Marginally identifiable innovation scaling.} We characterize the exact additive class of weightings whose residual energy survives row--column compression and build a bounded-budget additive squared gain for clipped innovations.
\item \textbf{Convergence, fused kernel, and evaluation.} We prove non-convex stationarity under controlled gradient error, implement a single-pass Triton kernel faster than fused AdamW at 550M/1B, and validate Marc across language, vision, ablations, and cross-optimizer extensions.
\end{itemize}

\section{Related Work}

\paragraph{Memory-efficient adaptive scaling.}
A central line of work reduces AdamW's optimizer state by approximating or coarsening the second moment. Adafactor factors each second-moment matrix into row and column averages and reconstructs coordinate scales via a rank-one product \citep{shazeer18a}. Adam-mini takes a blockwise view, assigning a single shared second-moment scalar to each parameter group \citep{adamini}. Lion goes further by dropping the second moment entirely and updating parameters with the sign of a momentum-blended gradient \citep{lion}. CAME retains two factored statistics to estimate update confidence on top of normalized gradients \citep{came}. Marc adopts Adafactor's lightweight row--column parameterization, but applies it only to the prediction-error residual rather than the full second moment. Table~\ref{tab:state} compares the resulting per-matrix state footprints.

\begin{table}[!ht]
\caption{Persistent optimizer state for an $m\times n$ matrix, with $s=m+n$. Counts exclude gradient buffers and temporary scratch storage.}\label{tab:state}
\centering\small
\begin{tabular*}{\columnwidth}{@{\extracolsep{\fill}}llr@{}}\toprule
Method & Stored scale statistic & Scalars\\\midrule
AdamW & Entrywise mean square & $2mn$\\
Adafactor$^*$ & Factored mean square & $s$\\
Lion & None & $mn$\\
Adam-mini$^\dagger$ & Group mean square & $mn+k$\\
CAME & Two factored statistics & $mn+2s$\\
\textbf{Marc} & Factored squared residual & $mn+s$\\\bottomrule
\end{tabular*}
\par\smallskip\raggedright\footnotesize $^*$Adding first-order momentum requires $+mn$ entries. $^\dagger$For a block partitioned into $k$ shared-scale groups.
\end{table}

\paragraph{Prediction residuals in adaptive optimizers.}
Using the discrepancy between an observed gradient and its momentum estimate has a natural precedent in adaptive optimization. AdaBelief replaces the raw second moment with the moving average of squared deviations from momentum, interpreting small deviations as high confidence in the update direction \citep{adabelief}. CAME computes a similar residual only after normalizing the gradient, using it to reweight the post-normalization step \citep{came}. Marc differs in both placement and purpose: it forms the residual directly in gradient units and uses its factored energy to reconstruct the portion of the second moment that squared momentum leaves unexplained.

\paragraph{Innovation clipping and robust filtering.}
From a filtering perspective, the difference between a newly observed gradient and the momentum that predicted it plays the role of a statistical \emph{innovation}. Robust Kalman filters bound the influence of outlying observations by clipping the gain-weighted innovation before folding it into the state estimate \citep[Eq.~(3.1)]{ruckdeschel2010rls}. Marc mirrors this two-channel structure: it separates the predictable historical direction from the fresh innovation, scales the innovation with a margin-identifiable gain, and clips each coordinate before combining the two channels.

\section{Method}

\subsection{Residual decomposition of the second moment}
Consider a matrix-valued parameter block with stochastic gradient $G_t$ at step $t$. Standard AdamW maintains moving averages of both the gradient $G_t$ and its entrywise square $G_t^2$, initialized at zero. Throughout this section, all products, powers, and divisions on matrices are taken entrywise unless noted otherwise.

A key structural identity---established in the tied-$\beta$ analysis of \citet[Appendix Eq.~(17)]{zhou2026hiddenratio}---shows that the second moment is not independent of the first: part of the coordinatewise scale is already encoded in the squared momentum.

\begin{theorem}[Common-decay residual decomposition; \citealp{zhou2026hiddenratio}, Appendix Eq.~(17)]\label{thm:decomp}
Let $M_t=\beta M_{t-1}+(1-\beta)G_t$ and $V_t=\beta V_{t-1}+(1-\beta)G_t^2$ with $0<\beta<1$ and $M_0=V_0=0$. Then $V_t=M_t^2+N_t$, where $N_0=0$ and
\[
N_t=\beta N_{t-1}+\beta(1-\beta)(G_t-M_{t-1})^2.
\]
\end{theorem}

For completeness, we include a self-contained induction proof in Appendix~\ref{app:resid}. Intuitively, $M_{t-1}$ acts as a one-step-ahead predictor for the incoming gradient $G_t$, so the residual matrix $N_t$ tracks the exponentially weighted squared prediction error \citep{west}. Crucially for our memory-compression goal, this decomposition isolates the exact effect of compression: if we retain $M_t$ densely and approximate only $N_t$ by a compressed estimate $\widetilde N_t$, the resulting error in the reconstructed second moment is simply $\widetilde N_t - N_t$, leaving the squared-momentum component untouched.

When gradients exhibit persistent coordinate structure---a common regime in deep neural networks where different channels or tokens maintain distinct magnitudes---the momentum absorbs most of the signal, shrinking $N_t$ relative to $V_t$. In the idealized case of a constant gradient, compressing only the residual reduces the factorization error by a factor of $\beta^t$ compared to factoring $V_t$ directly (conversely, rapidly alternating gradients can favor direct compression; see Appendix~\ref{app:resid}). Figure~\ref{fig:residual-vs-v} tests this effect on real 105M GPT pretraining trajectories: across all six tracked Transformer parameter blocks, factoring the residual $N_t$ consistently achieves lower relative Frobenius scale error than factoring the full second moment directly, cutting reconstruction error by $4.8\%$--$24.7\%$ at convergence.

\begin{figure*}[t]
\centering
\includegraphics[width=0.84\textwidth]{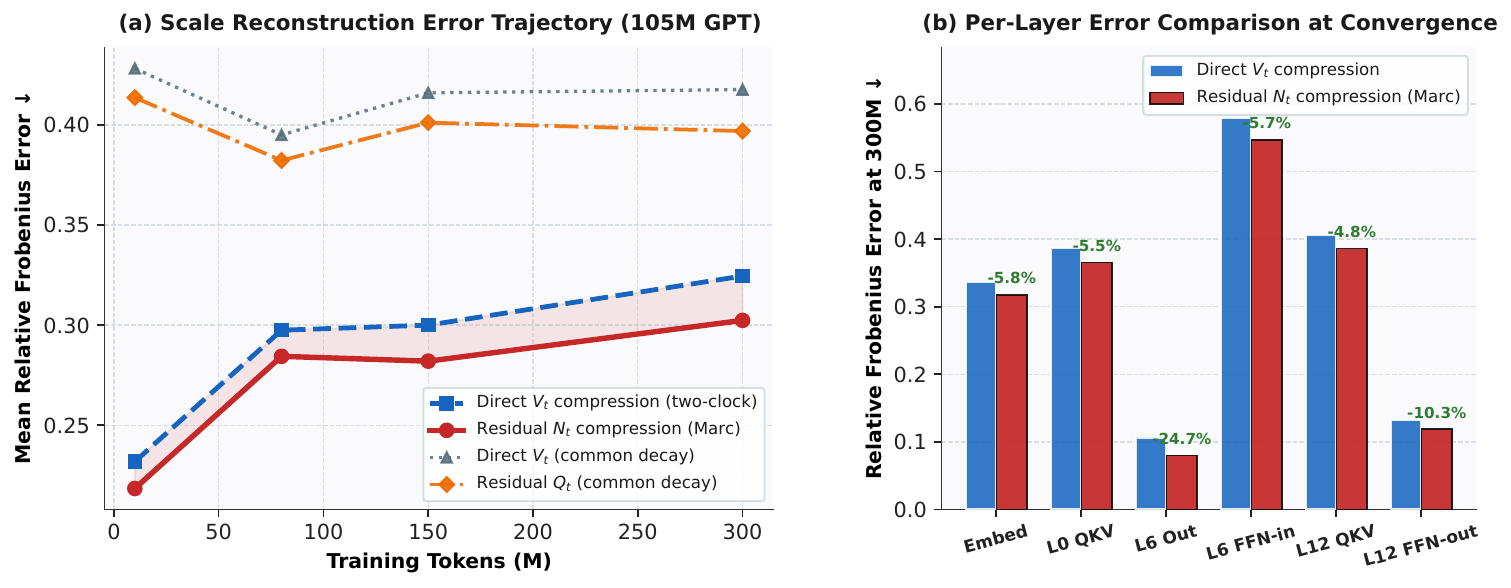}
\vspace{-2mm}
\caption{Residual ($N_t$) vs.\ direct second-moment ($V_t$) compression along a 105M GPT trajectory (10M--300M tokens). (a) Mean relative Frobenius error across six tracked matrices. (b) Per-layer error at 300M tokens; residual compression lowers error on every layer ($-4.8\%$ to $-24.7\%$).}
\label{fig:residual-vs-v}
\end{figure*}

\subsection{The sharp coefficient for unequal decays}
In practice, AdamW uses distinct decay rates for the first and second moments (typically $a=\beta_1=0.9$ and $b=\beta_2=0.999$). A natural question is how much of the squared momentum can still be subtracted from $V_t$ while guaranteeing a nonnegative remainder on every possible gradient sequence. By weighted Cauchy--Schwarz (proved in Appendix~\ref{app:resid}), the largest uniform coefficient $c_*$ such that $V_t \ge c_* M_t^2$ holds across all horizons is
\[
c_*=\frac{(1-b)(b-a^2)_+}{b(1-a)^2}.
\]
When $b \le a^2$, long gradient histories can drive this uniform lower bound to zero. Even when $b > a^2$, the exact nonnegative remainder $Q_t = V_t - c_* M_t^2$ satisfies the recursion
\begin{equation}\label{eq:q}
Q_t=bQ_{t-1}+\frac{1-b}{b}
\left[aG_t-\frac{b-a^2}{1-a}M_{t-1}\right]^2 .
\end{equation}
At standard AdamW decays ($a=0.9, b=0.999$), this yields $c_*\approx 0.01892$. In other words, insisting on an exact all-path two-decay identity would force more than $98\%$ of even a steady gradient's scale into the compressed term, largely defeating the purpose of retaining dense momentum.

\subsection{Reconstructing the historical direction}
To keep persistent coordinate scales at full resolution while still giving the residual energy a slower adaptation timescale, Marc adopts a practical two-clock proxy. Let $\row_i X$, $\col_j X$, and $\av X$ denote the row means, column means, and global mean of a matrix $X$. For $t\ge 2$, define the bias-corrected momentum $B = M_{t-1}/(1-\beta^{t-1})$ and the bias-corrected residual margins $R = r_{t-1}/(1-\rho^{t-1})$ and $C = c_{t-1}/(1-\rho^{t-1})$, where the raw margin vectors $r_t, c_t$ track the row and column averages of the latent residual energy
\begin{equation}
S_t=\rho S_{t-1}+(1-\rho)\beta(G_t-M_{t-1})^2,\qquad S_0=0 .
\label{eq:latent}
\end{equation}
Conceptually, $R$ and $C$ are the exact margins of the unmaterialized matrix $N = S_{t-1}/(1-\rho^{t-1})$. Unlike \eqref{eq:q}, centering the prediction error on $M_{t-1}$ and forming the proxy $B^2+N$ ensures that on a steady gradient, $B^2$ recovers the full coordinatewise scale at full precision while the slower clock $\rho$ governs how quickly sudden gradient spikes decay.

\textbf{Historical direction.}
Given a denominator floor $\kappa=10^{-30}$ and numerical stabilizer $e>0$, Marc reconstructs a rank-one residual estimate solely to normalize the historical direction:
\begin{equation}
\widetilde N_{ij}=\frac{R_iC_j}{\max(\bar R,\kappa)},\qquad
P_{ij}=\frac{B_{ij}}{\sqrt{B_{ij}^2+\widetilde N_{ij}+e}} .
\label{eq:history}
\end{equation}
Whenever $\bar R \ge \kappa$, $\widetilde N$ matches all observed row and column means of $N$. Because row--column factorization is not unique, individual entries of $P$ still carry some reconstruction error, which motivates handling the fresh gradient innovation more carefully.

\subsection{Scaling the current innovation}
At step $t$, the incoming batch provides a fresh innovation $G_t - B$ measuring how the new gradient deviates from the historical prediction. Scaling this innovation by a gain matrix $K$ passes a weighted historical residual energy $\ip{K^2}{N}_{\av}=\av(K^2 N)$. Because Marc discards the full matrix $N$ and stores only its margins $R$ and $C$, an arbitrary choice of $K$ can leave this energy budget completely unobservable.

To see why, consider two $2\times 2$ residual matrices with identical unit row and column means: one concentrating all its mass on the diagonal, and the other concentrating all its mass on the off-diagonal. A gain placed exclusively on the diagonal passes $100\%$ of the energy in the first case and $0\%$ in the second, even though both tables are indistinguishable from their margins. By contrast, a gain that depends only on row or column indices passes the exact same energy in both cases. The following theorem shows that this additive structure is not merely convenient---it is the \emph{exact} condition for margin identifiability.

\begin{definition}[Marginally identifiable budget]
For a fixed weight matrix $A$, the budget $\ip{A}{N}_{\av}$ is marginally identifiable if every two nonnegative matrices with identical row and column means yield the same value.
\end{definition}

\begin{theorem}[Exactly identifiable weights]\label{thm:margins}
A budget is marginally identifiable if and only if $A_{ij}=x_i+y_j$ for some row weights $x_i$ and column weights $y_j$. Its value is then completely determined by the margins:
\begin{equation}
\ip{A}{N}_{\av}=m^{-1}\sum_i x_iR_i+n^{-1}\sum_j y_j C_j.
\label{eq:budget}
\end{equation}
\end{theorem}

The proof (Appendix~\ref{app:margins}) perturbs arbitrary $2\times 2$ submatrices while holding all row and column sums fixed; invariance under every such perturbation forces the mixed second differences of $A$ to vanish, which characterizes additive matrices.

\textbf{Additive innovation gain.}
Theorem~\ref{thm:margins} directly guides our design of $K$. Let $a_i=\row_i B^2+R_i$, $b_j=\col_j B^2+C_j$, and $v_0=m^{-1}\sum_i a_i$ denote the exact row, column, and global means of the scale proxy $B^2+N$. For a mixing parameter $\alpha\in[0,1]$, Marc sets $K_{ij}$ to the nonnegative square root of
\begin{equation}
K_{ij}^2=\frac{\alpha}{v_0+e}+
\frac{1-\alpha}{2}\left(\frac{1}{a_i+e}+\frac{1}{b_j+e}\right).
\label{eq:gain}
\end{equation}
Because $K_{ij}^2$ is manifestly additive across rows and columns, the historical residual energy $H_N=\ip{K^2}{N}_{\av}$ and signal energy $H_B=\ip{K^2}{B^2}_{\av}$ are both exact functions of the stored margins, even when the guard $\kappa$ in \eqref{eq:history} is active. Moreover, this choice automatically normalizes the combined historical budget:

\begin{corollary}[Historical energy budget]\label{cor:energy}
For every gradient history, writing $u(z)=z/(z+e)$,
\begin{align}
H_N+H_B
&=\alpha\,u(v_0)+\tfrac{1-\alpha}{2}
 \big[\av_i u(a_i)+\av_j u(b_j)\big] \nonumber\\
&\le 1.
\end{align}
In particular, $\omega_t^2 H_N\le\omega_t^2(1-H_B)$.
\end{corollary}

Intuitively, Corollary~\ref{cor:energy} (proved in Appendix~\ref{app:margins}) guarantees that the innovation gain cannot blow up historical residual energy: the stronger the historical signal share $H_B$, the tighter the remaining budget $1-H_B$ left for residual noise. Note that $H_N$ measures past squared prediction errors; equating it directly to fresh-batch variance requires a mild calibration link between past and current noise levels.

To combine the historical direction and the fresh innovation, recall that bias-corrected momentum splits as $M_t/(1-\beta^t)=B+\omega_t(G_t-B)$ with $\omega_t=(1-\beta)/(1-\beta^t)$. Marc preserves this weighting, normalizes the two channels separately, and applies coordinatewise clipping to the scaled innovation:
\begin{equation}
 U_t=P+\clip_{[-\tau,\tau]}\!\left(\omega_t K(G_t-B)\right).
\label{eq:update}
\end{equation}
Algorithm~\ref{alg:marc} summarizes the full update for one matrix block.

\begin{algorithm}[!ht]
\caption{Marc for one matrix block}\label{alg:marc}
\begin{algorithmic}[1]
\REQUIRE $W_0$, steps $\eta_t$, decay $\lambda$, $\beta,\rho\in[0,1)$, $\alpha\in[0,1]$, $\tau,e>0$
\STATE Set $M_0=0$, $r_0=0$, $c_0=0$.
\FOR{$t=1,\ldots,T$}
\STATE Receive $G_t$ and set $E_t=G_t-M_{t-1}$.
\IF{$t=1$}
\STATE $U_1=G_1/\sqrt{\max(G_1^2,\av G_1^2)+e}$.
\ELSE
\STATE $d_M\gets 1-\beta^{t-1}$,\quad $d_N\gets 1-\rho^{t-1}$
\STATE $B\gets M_{t-1}/d_M$,\quad $R\gets r_{t-1}/d_N$,\quad $C\gets c_{t-1}/d_N$
\STATE Compute $P$ by \eqref{eq:history} and $K$ by \eqref{eq:gain}.
\STATE $U_t\gets P+\clip_{[-\tau,\tau]}(\omega_t K(G_t-B))$.
\ENDIF
\STATE $W_t=(1-\eta_t\lambda)W_{t-1}-\eta_t U_t$.
\STATE $M_t=\beta M_{t-1}+(1-\beta)G_t$.
\STATE $r_t=\rho r_{t-1}+(1-\rho)\beta\,\row(E_t^2)$,\quad $c_t=\rho c_{t-1}+(1-\rho)\beta\,\col(E_t^2)$.
\ENDFOR
\end{algorithmic}
\end{algorithm}

\subsection{Design choices, variance control, and memory footprint}
We fix Marc's default hyperparameters across all language and vision experiments without per-task tuning: $\beta=0.9$, $\rho=0.999$, $\alpha=0.5$, $\tau=2$, and $e=10^{-16}$. Tensors of rank two or higher flatten dimensions after the first into columns, while 1D vectors and scalars retain a dense residual accumulator (Appendix~\ref{app:impl}). For an $m\times n$ matrix in FP32, Marc stores $4(mn+m+n)$ bytes of recurrence state versus $8mn$ bytes for AdamW---a ratio of $(1+1/m+1/n)/2$, approaching $50\%$ savings on large weight matrices.

\paragraph{Why combine global and local squared gains?}
Within the additive family permitted by Theorem~\ref{thm:margins}, Equation~\eqref{eq:gain} convexly combines a global floor $\alpha/(v_0+e)$ with symmetric row and column terms. The global term prevents individual entries with abnormally large row or column scales from receiving vanishing innovation gain, while the equal-weighted row and column terms preserve transpose symmetry and act as the inverse harmonic mean of $a_i+e$ and $b_j+e$. Simply averaging the scales first and inverting would break additivity and forfeit exact margin identifiability.

\paragraph{Conditional variance and step envelope.}
Conditioning on the optimizer history $\F_{t-1}$ before drawing the batch at step $t$, the historical direction $P$ is deterministic and all randomness enters exclusively through the clipped innovation.

\begin{assumption}[Fresh-sample variation]\label{as:variance}
Let $\F_{t-1}$ denote the filtration before drawing the current batch. For $t\ge2$, each gradient coordinate $G_{t,ij}$ has finite conditional variance $\nu_{t,ij}$ given $\F_{t-1}$.
\end{assumption}

\begin{lemma}[Conditional innovation variance]\label{lem:var}
Under Assumption~\ref{as:variance}, $\Var(P_{ij}\mid\F_{t-1})=0$ and
\begin{equation}
\Var(U_{t,ij}\mid\F_{t-1})
\le\min\{\omega_t^2 K_{ij}^2\nu_{t,ij},\,\tau^2\}.
\end{equation}
\end{lemma}

If the fresh batch variance is calibrated to the stored margins in the sense that $\row_i\nu_t\le cR_i$ and $\col_j\nu_t\le cC_j$ for some $c>0$, then averaging Lemma~\ref{lem:var} immediately yields an overall variance bound governed by Corollary~\ref{cor:energy}:
\begin{equation}
\av_{ij}\Var(U_{t,ij}\mid\F_{t-1})
 \le c\,\omega_t^2 H_N \le c\,\omega_t^2(1-H_B).
\label{eq:cal}
\end{equation}
Finally, because $|P_{ij}|\le 1$ and the innovation is clipped to $[-\tau,\tau]$, every Marc update obeys a strict coordinatewise amplitude envelope:

\begin{corollary}[Direction envelope]\label{cor:bound}
Before decoupled weight decay, $\norm{U_1}_\infty\le1$ and $\norm{U_t}_\infty\le1+\tau$ for all $t\ge2$.
\end{corollary}

Both Lemma~\ref{lem:var} and Corollary~\ref{cor:bound} hold without assuming coordinate independence or unbiased gradients; their proofs appear in Appendix~\ref{app:noise}.

\section{Convergence Analysis}

While Lemma~\ref{lem:var} and Corollary~\ref{cor:bound} control the magnitude and variance of a single update, establishing global convergence also requires verifying that the update remains aligned with the true objective gradient over time. Let $w\in\R^d$ stack all trainable parameters, $h_t=\nabla F(w_{t-1})$ denote the true gradient, and $G_t$ denote the stacked stochastic gradient input at step $t$.

\begin{assumption}[Objective and gradient oracle]\label{as:descent}
The objective $F$ is $L$-smooth and bounded below by $F_*$. The optimizer input satisfies $\norm{G_t}_\infty\le g_*$ almost surely and $(\E\norm{G_t-h_t}_2^2)^{1/2}\le\delta$ for all $t$. We analyze constant step size $\eta>0$, fixed Marc hyperparameters, and $\lambda=0$.
\end{assumption}

Here $\delta$ captures the root-mean-square error of the gradient oracle after any preprocessing; for an unbiased mini-batch of $b$ independent samples with total variance $\sigma^2$, this gives $\delta\le \sigma/\sqrt b$.

\begin{proposition}[Stationarity under controlled gradient error]\label{prop:station}
Under Assumption~\ref{as:descent}, let $D=\sqrt d(1+\tau)$ and let $q=\max(1,\max_{\text{blocks}}\min(m,n))$. Define the spectral floor $\gamma=[e+g_*^2(1+4\beta q)]^{-1/2}$ and tracking error scale $s=[2L\eta D/(1-\beta)+3\delta]/\sqrt e$. For any horizon $T\ge2$ with finite initial gap $\Delta_1=\E F(w_1)-F_*$,
\begin{align}
\frac1{T-1}\sum_{t=2}^T\E\norm{h_t}_2^2
\le \frac{2\Delta_1}{\gamma\eta(T-1)}
+\frac{L\eta D^2}{\gamma}+\frac{s^2}{\gamma^2}.
\label{eq:rate}
\end{align}
\end{proposition}

\paragraph{Proof intuition and rate.}
The complete proof of Proposition~\ref{prop:station}, together with extensions to nonzero decoupled weight decay and a fixed-batch relative-error regime, is deferred to Appendix~\ref{app:descent}. Conceptually, the argument proceeds in three steps. First, because gradients are bounded by $g_*$, the reconstructed historical preconditioner in \eqref{eq:history} is uniformly bounded above by $e^{-1/2}$ and below by the positive spectral floor $\gamma$, guaranteeing a strict positive-definite descent term $\langle h_t, \hist_t h_t\rangle \ge \gamma\norm{h_t}_2^2$. Second, the step envelope (Corollary~\ref{cor:bound}) limits parameter drift to $\eta D$ per iteration, so the exponentially weighted momentum $B$ tracks the moving gradient $h_t$ up to an $O(L\eta D/(1-\beta)+\delta)$ lag. Third, because coordinatewise clipping is nonexpansive and fixes zero, the innovation channel cannot amplify the deviation from the preconditioned gradient beyond $s$. Combining these estimates with $L$-smoothness and Young's inequality yields \eqref{eq:rate}.

Setting $\eta\asymp T^{-1/2}$ and $\delta^2=O(T^{-1/2})$ yields an $O(T^{-1/2})$ average squared gradient norm, reaching $\varepsilon$-stationarity in $O(\varepsilon^{-2})$ updates (or $O(\varepsilon^{-3})$ sample gradients with batch sizes growing as $\Theta(\sqrt T)$). With a fixed batch size under constant additive noise, the third term leaves a non-vanishing noise floor proportional to $\delta^2/e$, a standard artifact of worst-case clipping analyses; Appendix~\ref{app:relative} shows that exact $O(T^{-1/2})$ convergence is recovered at a fixed batch size whenever the oracle noise scales proportionally with the gradient norm.

\begin{figure*}[t]
\centering
\includegraphics[width=0.93\textwidth]{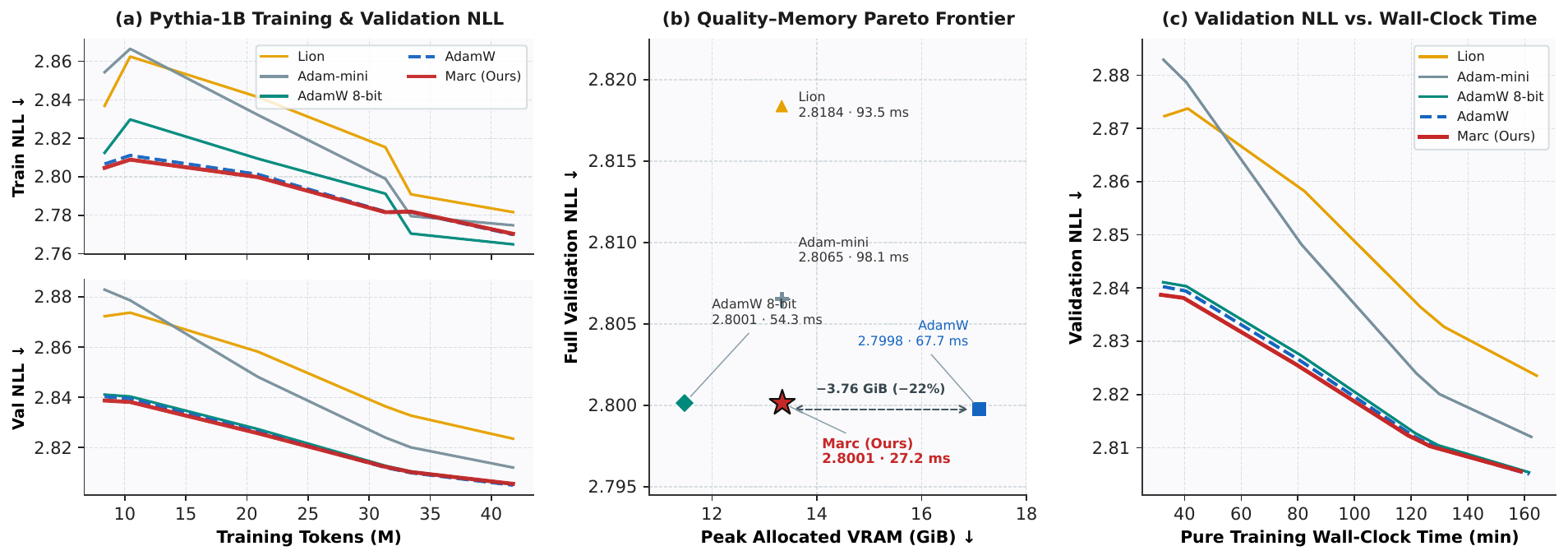}
\vspace{-2mm}
\caption{Pythia-1B continued pretraining (two-seed means, 41.77M tokens). (a) Train (top) and validation (bottom) NLL vs.\ tokens. (b) Quality--memory Pareto frontier with optimizer latency; Marc saves $3.76$\,GiB ($-22.0\%$) vs.\ AdamW at $2.49\times$ faster optimizer steps. (c) Validation NLL vs.\ wall-clock time.}
\label{fig:pythia1b}
\end{figure*}

\section{Experiments}\label{sec:experiments}

\subsection{Protocol and memory accounting}
Within each paired seed, all optimizers share the exact same parameter initialization, data order, and held-out evaluation splits. We evaluate Marc across four main regimes spanning language and vision:
(i) \textbf{Pythia-1B continued pretraining} \citep{biderman2023pythia} on 41.77M FineWeb-Edu tokens \citep{penedo2024fineweb} across two seeds;
(ii) \textbf{550M GPT pretraining from scratch} on 1B FineWeb-Edu tokens, paired with both an isolated implementation speed/memory benchmark and an 8-task zero-shot downstream evaluation suite;
(iii) \textbf{225M GPT pretraining from scratch under a WSD schedule} (150M tokens, three seeds); and
(iv) \textbf{Vision Transformer classification} from scratch on Tiny-ImageNet-200 (ViT-S/16 at $224\times224$, 150 epochs) and CIFAR-100 (ViT-S/4, 150 epochs, three seeds, used for component ablations).
Appendix~\ref{app:experiments} details all hyperparameters, seed counts, and additional stress tests.

We count persistent optimizer tensors, including Marc's derived caches, in bytes per parameter (B/param). Peak allocated memory is the maximum device tensor allocation during training (weights, gradients, activations, and workspace). Optimizer step latency is measured with CUDA events around \texttt{optimizer.step}, separated from pure training wall-clock time. Following convention, training and validation curves plot negative log-likelihood (NLL), while summary tables report perplexity ($\mathrm{PPL}=\exp(\mathrm{NLL})$) so endpoint differences are directly legible.

\subsection{Pythia-1B continued pretraining}
Figure~\ref{fig:pythia1b} compares five optimizers on Pythia-1B continued pretraining across two paired seeds (per-seed perplexity and 6-task downstream evaluations are in Tables~\ref{tab:cpt-seeds}--\ref{tab:pythia-downstream}). Marc uses $4.009$ B/param of optimizer state versus $8.000$ for fused AdamW, reducing peak allocated memory from $17.10$ to $13.34$ GiB ($-22.0\%$). On the full held-out splits, Marc matches AdamW within $0.006$ validation perplexity ($16.447$ vs.\ $16.441$, $+0.00037$ NLL) and $0.006$ test perplexity ($15.974$ vs.\ $15.968$), while completing the optimizer step in $27.2$ ms versus $67.7$ ms for fused AdamW ($2.49\times$ faster) and $54.3$ ms for 8-bit AdamW ($2.00\times$ faster). Lion ($16.750$ val PPL, $93.5$ ms) and Adam-mini ($16.552$ val PPL, $98.1$ ms) both finish at higher perplexity and slower optimizer steps despite using comparable state ($\approx 4.00$ B/param). On the 6-task downstream suite (Table~\ref{tab:pythia-downstream}), Marc ($58.76\%$) matches AdamW ($58.78\%$) and Adam-mini ($58.78\%$) and exceeds Lion ($58.14\%$).

\begin{figure*}[t]
\centering
\includegraphics[width=0.93\textwidth]{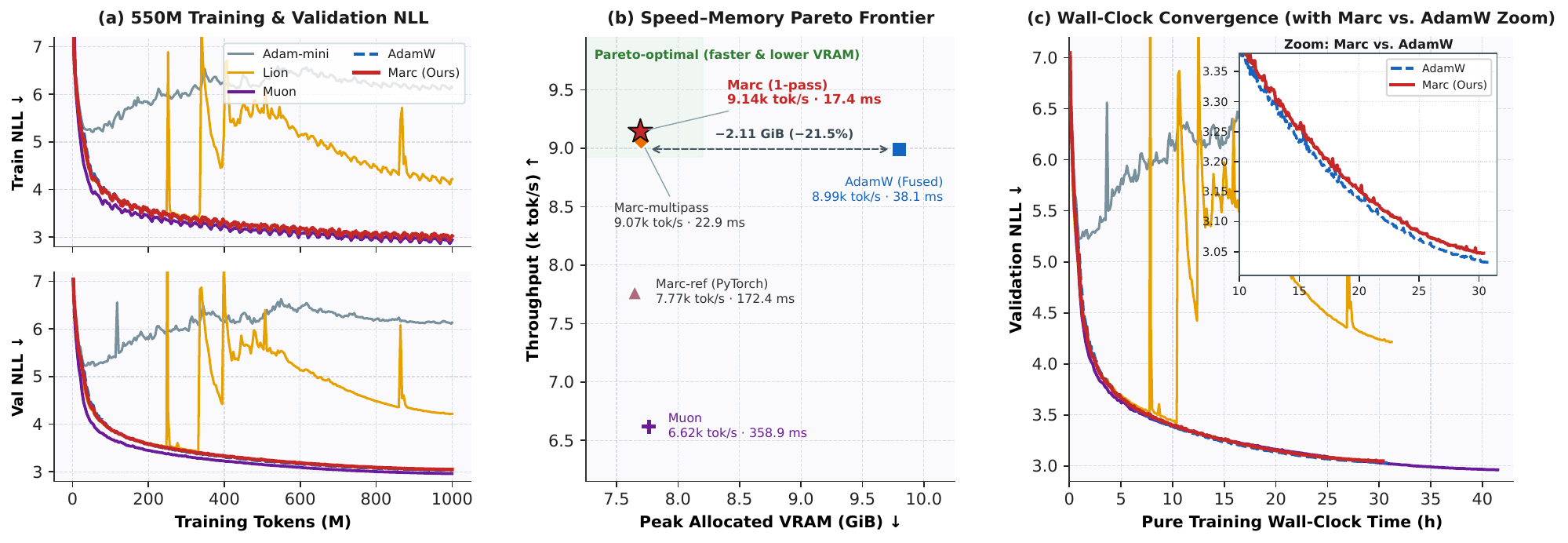}
\vspace{-2mm}
\caption{550M GPT pretraining from scratch (1B FineWeb-Edu tokens). (a) Train (top) and validation (bottom) NLL vs.\ tokens. (b) Speed--memory Pareto frontier ($n=3$): single-pass Marc reaches $9.14$k tok/s ($17.4$\,ms opt) while saving $2.11$\,GiB ($-21.5\%$) vs.\ AdamW. (c) Wall-clock convergence with a Marc vs.\ AdamW zoom.}
\label{fig:550m}
\end{figure*}

\subsection{550M pretraining from scratch and 8-task downstream evaluation}
Figure~\ref{fig:550m} reports 550M GPT pretraining on 1B tokens alongside isolated throughput/memory measurements (Table~\ref{tab:speed-all}). Marc cuts optimizer state in half ($4.013$ vs.\ $8.000$ B/param) and reduces peak allocated VRAM by $21.5\%$ ($7.69$ vs.\ $9.80$ GiB in the controlled speed benchmark; $8.59$ vs.\ $10.70$ GiB during full 1B-token training). In wall-clock efficiency, single-pass Triton Marc reaches $9{,}143$ tok/s ($17.45$ ms optimizer step), outperforming both fused AdamW ($8{,}991$ tok/s, $38.06$ ms, $2.18\times$ slower optimizer step) and Muon ($6{,}617$ tok/s, $358.93$ ms, $20.6\times$ slower optimizer step; $+38.2\%$ higher end-to-end throughput for Marc). At 1B tokens, Marc reaches $21.06$ validation PPL ($20.42$ test PPL) versus $20.74$ ($20.11$) for AdamW and $19.36$ ($18.78$) for Muon, whereas Lion ($67.72$ val PPL) and Adam-mini ($460.61$ val PPL) destabilize under the transfer recipe.

To evaluate downstream generalization beyond token-level perplexity, Table~\ref{tab:550m-downstream} evaluates all five 550M checkpoints zero-shot across an 8-task modern evaluation suite (OLMES core discriminative tasks plus SciQ). Notably, \textbf{Marc ranks first overall ($43.37\%$ average)}, slightly ahead of AdamW ($43.26\%$, $+0.11$ pp) and ahead of Muon by $+0.99$ pp ($42.38\%$), while winning 4 of the 8 tasks outright (SciQ, BoolQ, PIQA, and OpenBookQA). Thus, despite Muon's lower token perplexity, Marc achieves superior downstream transfer at substantially higher throughput and half the optimizer state of AdamW.

\begin{table*}[t]
\caption{550M GPT (1B tokens) perplexity and 8-task zero-shot downstream accuracy (\%, acc/acc-norm). Bold marks the best result per column. Marc achieves the highest 8-task macro-average ($43.37\%$) and ranks first on 4/8 benchmarks at half the optimizer state of AdamW.}
\label{tab:550m-downstream}
\centering
\scriptsize
\setlength{\tabcolsep}{3.8pt}
\begin{tabular*}{\textwidth}{@{\extracolsep{\fill}}lrrrrrrrrrrrr@{}}
\toprule
Method & State & Val PPL$\downarrow$ & Test PPL$\downarrow$ & SciQ & BoolQ & PIQA & WinoG. & OBQA & HellaS. & ARC-C & CSQA & \textbf{Avg-8}$\uparrow$\\
\midrule
\textbf{Marc (Ours)} & 4.01 & 21.06 & 20.42 & \textbf{64.10} & \textbf{62.14} & \textbf{61.92} & 52.17 & \textbf{31.80} & 30.79 & 24.40 & 19.66 & \textbf{43.37}\\
AdamW & 8.00 & 20.74 & 20.11 & 63.90 & 61.35 & 60.99 & \textbf{52.57} & 30.60 & 31.45 & 25.43 & \textbf{19.82} & 43.26\\
Muon & 4.16 & \textbf{19.36} & \textbf{18.78} & 61.90 & 56.02 & 61.37 & 51.70 & 30.60 & \textbf{31.87} & \textbf{26.19} & 19.41 & 42.38\\
Lion & 4.00 & 67.72 & 66.50 & 42.90 & 59.33 & 52.83 & 50.04 & 24.20 & 26.48 & 22.87 & 19.66 & 37.29\\
Adam-mini & 4.00 & 460.61 & 466.34 & 24.10 & 37.80 & 50.76 & 49.17 & 24.00 & 25.85 & 23.72 & 19.33 & 31.84\\
\bottomrule
\end{tabular*}
\end{table*}

\subsection{225M WSD pretraining and ViT-S/16 image classification}
Table~\ref{tab:225m-vit} summarizes two complementary settings: multi-seed from-scratch language pretraining under a Warmup--Stable--Decay (WSD) schedule (left, 225M GPT, 150M tokens, three seeds) and higher-resolution vision classification (right, ViT-S/16 on Tiny-ImageNet-200 at $224\times224$, 150 epochs, single-seed interim result while multi-seed runs complete).

On \textbf{225M WSD} (convergence curves in Figure~\ref{fig:app-225m}), Marc achieves $37.09\pm0.11$ validation PPL, outperforming AdamW ($37.91\pm0.28$, $-0.82$ PPL), Adafactor ($38.31\pm0.29$), 8-bit AdamW ($38.40\pm0.28$), and Adam-mini ($41.40\pm2.71$) while remaining close to Lion ($36.92\pm0.02$) and reducing peak VRAM from $7.06$ to $6.20$ GiB. On \textbf{ViT-S/16 Tiny-ImageNet-200} (trajectory in Figure~\ref{fig:app-vit16}), Marc-aligned achieves $52.72\%$ best top-1 accuracy ($76.19\%$ top-5), beating AdamW by \textbf{$+5.71$ top-1 points} ($47.01\%$) at half the optimizer state ($4.05$ vs.\ $8.00$ B/param), while 2D-orthogonalized Muon ($61.97\%$) and sign-based Lion ($56.18\%$) lead on pure vision classification. On ViT-S/4 CIFAR-100 across three seeds (Table~\ref{tab:vit-seeds}), Marc similarly outperforms AdamW by $+3.90$ points under the shared recipe ($59.92\%$ vs.\ $56.02\%$) and reaches $62.70\%$ under the decay-aligned recipe while avoiding Lion's seed-44 instability ($35.65\%$).

\begin{table*}[t]
\caption{Left: 225M GPT pretraining under a WSD schedule (150M tokens, mean $\pm$ SD over three seeds, perplexity $\downarrow$). Right: ViT-S/16 (21.7M) on Tiny-ImageNet-200 ($224\times224$, 150 epochs, single-seed results; multi-seed confirmation in progress).}
\label{tab:225m-vit}
\centering
\scriptsize
\begin{minipage}[t]{0.53\textwidth}
\centering
\textbf{(a) 225M GPT + WSD Schedule (3 Seeds)}\\[3pt]
\setlength{\tabcolsep}{4pt}
\begin{tabular}{lrrr}
\toprule
Method & Val PPL$\downarrow$ & State (B/p) & Peak (GiB)\\
\midrule
Lion & \textbf{36.92 $\pm$ 0.02} & 4.000 & 6.20\\
\textbf{Marc (Ours)} & \textbf{37.09 $\pm$ 0.11} & 4.017 & 6.20\\
AdamW & 37.91 $\pm$ 0.28 & 8.000 & 7.06\\
Adafactor & 38.31 $\pm$ 0.29 & 0.006 & 5.34\\
AdamW 8-bit & 38.40 $\pm$ 0.28 & 2.033 & 5.79\\
Adam-mini & 41.40 $\pm$ 2.71 & 4.003 & 6.20\\
\bottomrule
\end{tabular}
\end{minipage}
\hfill
\begin{minipage}[t]{0.44\textwidth}
\centering
\textbf{(b) ViT-S/16 Tiny-ImageNet-200 (1 Seed)}\\[3pt]
\setlength{\tabcolsep}{4pt}
\begin{tabular}{lrrr}
\toprule
Method & Best Top-1$\uparrow$ & Final Top-5$\uparrow$ & State (B/p)\\
\midrule
Muon & \textbf{61.97\%} & \textbf{81.41\%} & 4.09\\
Lion & 56.18\% & 79.68\% & 4.00\\
\textbf{Marc-aligned} & \textbf{52.72\%} & \textbf{76.19\%} & 4.05\\
AdamW & 47.01\% & 72.06\% & 8.00\\
\bottomrule
\end{tabular}
\end{minipage}
\end{table*}

\begin{figure*}[t]
\centering
\includegraphics[width=0.82\textwidth]{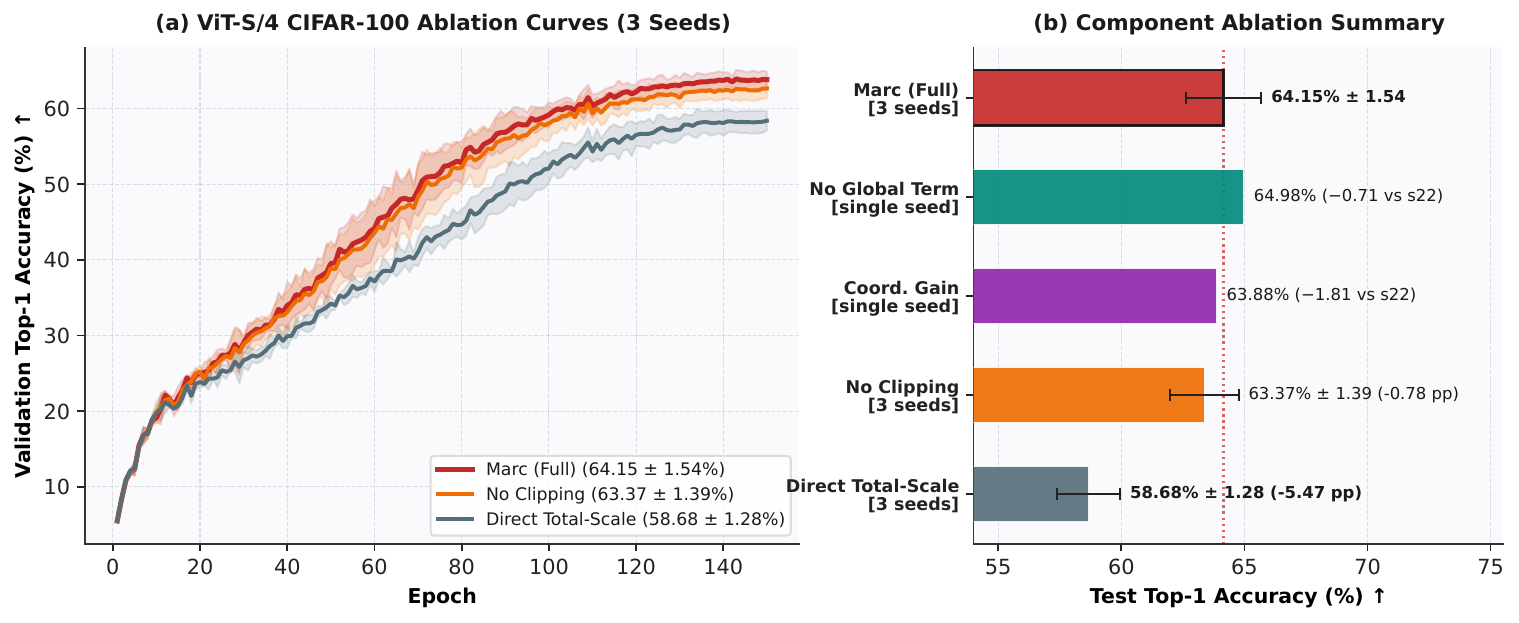}
\vspace{-2mm}
\caption{ViT-S/4 (CIFAR-100) component ablations. (a) Three-seed mean $\pm$ SD validation top-1 curves. (b) Final test top-1 summary across three-seed core ablations and single-seed gain-structure checks.}
\label{fig:vit-ablation}
\end{figure*}

\subsection{Ablations, fused kernel throughput, and extensions}
\paragraph{Component ablations on ViT-S/4.}
Figure~\ref{fig:vit-ablation} isolates each component of Marc on ViT-S/4 CIFAR-100. Across three paired seeds, full Marc achieves $64.15\pm1.54\%$ test top-1 accuracy. Replacing residual compression with direct total-scale factorization (Direct Total-Scale) drops accuracy sharply to $58.68\pm1.28\%$ (\textbf{$-5.47$ pp}), providing direct empirical confirmation of Theorem~\ref{thm:decomp}. Removing coordinatewise innovation clipping drops accuracy to $63.37\pm1.39\%$ ($-0.78$ pp across all three seeds), and in high-LR 105M stress tests (Table~\ref{tab:app-stress}) removing clipping causes severe instability at $4\times$ LR ($498.6$ vs.\ $169.1$ PPL). Replacing the additive squared gain with a coordinatewise gain ($-1.81$ pp) or removing the global mixing term ($-0.71$ pp) also degrades performance relative to the paired baseline.

\paragraph{Fused single-pass Triton kernel.}
The single-pass Triton kernel accumulates partial row and column sums of squared momentum and prediction error during parameter and momentum writeback, reusing the dense memory traffic of the update. Across isolated multi-replicate benchmarks (Table~\ref{tab:speed-all}), single-pass Marc accelerates the optimizer step over PyTorch reference by $9.88\times$ at 550M ($17.45$ vs.\ $172.43$ ms) and $10.56\times$ at Pythia-1B ($27.16$ vs.\ $286.77$ ms), and is \textbf{$2.18\times$ faster than fused AdamW at 550M} ($17.45$ vs.\ $38.06$ ms) and \textbf{$2.49\times$ faster at Pythia-1B} ($27.16$ vs.\ $67.83$ ms).

\paragraph{Cross-optimizer transferability.}
Appendix~\ref{app:extensions} (Figure~\ref{fig:app-ext} and Table~\ref{tab:app-ext}) further shows that Marc's residual-compression and energy-budget mechanism transfers cleanly to other optimizer families: Marc--Adam-mini improves validation NLL over Adam-mini by $-0.12/-0.35/-1.18$ across $1\times/2\times/4\times$ LR at identical state; Marc--Adafactor improves over Adafactor by $-0.20/-0.21/-0.31$ NLL and eliminates $4\times$ LR degradation; and Marc--Muon reduces auxiliary non-matrix state by $11\%$ (105M) to $16.9\%$ (Pythia-1B, $-0.77$ GiB VRAM, $-19.5$ ms/step) while improving $4\times$ LR NLL over native Muon.

\section{Conclusion}\label{sec:conclusion}
We presented Marc, a memory-efficient adaptive optimizer that retains dense momentum, factors only the prediction-error residual, and scales a clipped innovation with an additive squared gain whose historical energy budget is exact from row and column means. In single-pass Triton execution, Marc cuts optimizer state nearly in half and runs faster per step than fused AdamW at 550M and 1B scales while matching or exceeding AdamW across language pretraining, downstream benchmarks, and ViT classification. Ablations confirm the roles of residual compression and innovation clipping, and extensions show transferability to Adam-mini, Adafactor, and Muon. Relaxing the bounded-gradient assumption and testing at multi-billion-parameter horizons remain open directions.
\bibliographystyle{icml2025}
\bibliography{references}
\clearpage\onecolumn\appendix
\section{Online Decomposition and the Choice of Compression Target}
\label{app:resid}
We use ordinary Euclidean norms after vectorizing a tensor, and take matrix squares in moment recurrences entrywise. For a matrix $X$, let $\av X=(mn)^{-1}\sum_{ij}X_{ij}$, and write $\row X$ and $\col X$ for its vectors of row and column means. Throughout the proofs, the stabilizer $e>0$ lies \emph{inside} each squared scale, and claims about stored statistics hold in exact arithmetic.

\subsection{Proof of Theorem~\ref{thm:decomp} (Common-decay decomposition)}
\begin{proof}
For any scalars $x,y$ and $\beta\in(0,1)$, the difference between a weighted average of squares and the square of the weighted average is
\[
\beta x^2+(1-\beta)y^2-[\beta x+(1-\beta)y]^2=\beta(1-\beta)(y-x)^2.
\]
Setting $x=M_{t-1}$ and $y=G_t$, and adding $\beta(V_{t-1}-M_{t-1}^2)$ to both sides, gives
$V_t-M_t^2=\beta(V_{t-1}-M_{t-1}^2)+\beta(1-\beta)(G_t-M_{t-1})^2$.
Since $M_0=V_0=N_0=0$, induction on $t$ yields $V_t=M_t^2+N_t$.
\end{proof}

\subsection{Sharp coefficient for unequal decays}
\begin{proof}
Fix a coordinate and a horizon $t$. With $u_k=G_{t-k}$, $p_k=(1-a)a^k$ and $w_k=(1-b)b^k$, the zero initial conditions give $M_t=\sum_k p_ku_k$ and $V_t=\sum_k w_ku_k^2$, where $0\le k<t$. Weighted Cauchy--Schwarz yields
\[
 M_t^2=\left(\sum_k(p_k/\sqrt{w_k})(\sqrt{w_k}u_k)\right)^2
 \le V_t\sum_k p_k^2/w_k=V_t/c_t .
\]
Choose $u_k=s(a/b)^k$ with $s\ne0$, interpreting zeroth powers as one. The two factors in Cauchy--Schwarz are proportional as vectors in $k$ and $M_t\ne0$. Hence $c_t$ is attained. Summing the geometric series gives the stated infimum when $a^2/b<1$. At equality the sum is $t$, and above one it grows exponentially, so in both regimes the uniform coefficient is zero. For any $c>c_*$ choose a finite $t$ with $c_t<c$ and use its equality path. This proves sharpness even when the infimum is only approached.

To obtain an independent online residual, put $m=M_{t-1},g=G_t$ and subtract $b(V_{t-1}-cm^2)$ from $V_t-cM_t^2$. The resulting quadratic $Am^2+Bmg+Cg^2$ has
\[
 A=c(b-a^2),\quad B=-2ca(1-a),\quad C=1-b-c(1-a)^2 .
\]
Its determinant is $AC-B^2/4=c[(b-a^2)(1-b)-cb(1-a)^2]$. For $b>a^2$ the unique nonzero root is $c_*$. Substitution gives precisely the nonnegative square in \eqref{eq:q}. Induction from zero gives the identity, and subtraction gives the error transfer. If $b=0$ and $a>0$, the path $(1,0)$ forces a zero all-horizon coefficient. If both are zero, $V_t=M_t^2$ and the sharp coefficient is one.
\end{proof}
In the following matched-decay calculation write $a=b=\beta$. The historical distribution then has remaining mass $\beta^t$ on the zero initial observation.

\paragraph{Two clocks and bias correction.}
Let $z=1-\beta^t>0$, $\widehat V=V_t/z$ and $\widehat M=M_t/z$. Even with $\rho=\beta$, normalization yields
\begin{equation}
\widehat V-\widehat M^2=Q_t/z-(1-z)\widehat M^2 .
\end{equation}
Thus $\widehat M^2+Q_t/z$ differs from $\widehat V$ by $\beta^t\widehat M^2$. When $\rho\ne\beta$, the latent stored energy has weights $\beta(1-\rho)\rho^{t-s}$ on $(G_s-M_{s-1})^2$ instead of $\beta(1-\beta)\beta^{t-s}$. No common bias-correction scalar equates these sequences of weights in general. The implementation deliberately uses the faster average for direction and a longer energy history for scale.

\subsection{Two Equal-Budget Comparisons}
For $X\ge0$, use $\recon(X)_{ij}=(\row_iX)(\col_jX)/\av X$ if $\av X>0$, and $\recon(0)=0$. Set $\EE(X)=\|\recon(X)-X\|_F$. This diagnostic reconstruction has no denominator floor. Homogeneity $\recon(cX)=c\recon(X)$ for $c\ge0$ implies $\EE(cX)=c\EE(X)$.

\paragraph{Persistent signal.}
Fix $G_s=G$ for $1\le s\le t$ and set $z=1-\beta^t$. Then $M_t=zG$, $V_t=zG^2$ and $Q_t=z(1-z)G^2$. The direct error is $z\EE(G^2)$ and the residual error is $z(1-z)\EE(G^2)$. Their ratio, when defined, is exactly $\beta^t$. For example $G=\left(\begin{smallmatrix}2&1\\1&2\end{smallmatrix}\right)$ has constant row and column mean square $5/2$, while its actual squared entries are $4$ and $1$. The improvement grows as momentum learns the pattern. When $\EE(G^2)=0$, both reconstructions are exact.

\paragraph{Sign reversals.}
Take $G_1=\boldsymbol{1}$ and $G_2=\left(\begin{smallmatrix}1&-1\\-1&1\end{smallmatrix}\right)$. Then $V_2=(1-\beta^2)\boldsymbol{1}$ and $\EE(V_2)=0$. On the diagonal, $M_2=(1-\beta)(\beta+1)$; off the diagonal it is $(1-\beta)(\beta-1)$. The squared diagonal and off-diagonal entries differ by $4\beta(1-\beta)^2>0$ for $0<\beta<1$. Hence $Q_2=V_2-M_2^2$ has two distinct values and equal row and column averages. Its product table is constant, giving $\EE(Q_2)>0$. The examples compare reconstruction on the same trace. Independent training runs need not visit the same points.

\section{Which Residual Budgets Survive Compression?}
\label{app:margins}
\subsection{Proof of Theorem 2}
\begin{proof}
Write $\ip{A}{N}_{\av}=(mn)^{-1}\sum_{ij}A_{ij}N_{ij}$. If $A_{ij}=x_i+y_j$, sum the $x_i$ terms along rows and the $y_j$ terms along columns. The result is $m^{-1}\sum_i x_iR_i+n^{-1}\sum_j y_j C_j$, which only uses the observed quantities.

Conversely, fix distinct rows $i,k$ and columns $j,\ell$. Let $D$ have entries $+1$ at $(i,j),(k,\ell)$, entries $-1$ at $(i,\ell),(k,j)$, and zeros elsewhere. The all-ones table and $\boldsymbol{1}+uD$ have identical margins and are nonnegative for $|u|\le1$. Identifiability therefore implies
\begin{equation}
0=mn\ip{A}{D}_{\av}=A_{ij}-A_{i\ell}-A_{kj}+A_{k\ell}.
\label{eq:rectangle}
\end{equation}
Taking $k=\ell=1$ as reference indices gives $A_{ij}=A_{i1}+A_{1j}-A_{11}$. Choose $x_i=A_{i1}$ and $y_j=A_{1j}-A_{11}$; the reference row and column satisfy this identity directly. If $m=1$ or $n=1$, every weight already has an additive representation. The ambiguity $x_i\mapsto x_i+c$, $y_j\mapsto y_j-c$ leaves both $A$ and the computed budget unchanged.
\end{proof}

\paragraph{Gains that depend on the observed margins.}
Fix compatible positive $R,C$. The product table $N^0_{ij}=R_iC_j/\bar R$ is strictly positive and has those margins. Every rectangle admits a sufficiently small perturbation $N^0\pm uD$ inside that set. A gain selected from $B,R,C$ stays fixed as $N$ varies, so the proof applies to each such fixed set. When $R_i=0$ or $C_j=0$, nonnegativity forces the corresponding entries of every feasible table to vanish. Only the submatrix on positive rows and columns is constrained by the converse. For the all-zero table every budget is zero. This explains the universal quantifier in Theorem 2.

\paragraph{An indistinguishability bound.}
On a compatible pair $N^\pm=N^0\pm uD$, any estimator that sees only the margins must give the same prediction. Its maximum absolute error over the pair is at least $|u|\,|A_{ij}-A_{i\ell}-A_{kj}+A_{k\ell}|/(mn)$, half the distance between the two true budgets. For instance take $m=n=2$, $N^0=\boldsymbol{1}$, $u=1$, and $A$ equal to one on the diagonal and zero off it. The two budgets are $1$ and $0$. The bound $1/2$ is attained by predicting their midpoint. This failure is present with infinite numerical precision.

\subsection{Proof of Corollary 1 and the Denominator Guard}
\begin{proof}
Set $X=B^2+N$. Its row means, column means and global mean are $a_i,b_j,v_0$, respectively. Split the squared gain into its global, row and column terms. Direct summation gives
\[
\ip{K^2}{X}_{\av}
=\alpha\frac{v_0}{v_0+e}+
 \frac{1-\alpha}{2}\left(\frac{1}{m}\sum_i\frac{a_i}{a_i+e}
 +\frac{1}{n}\sum_j\frac{b_j}{b_j+e}\right).
\]
Each ratio belongs to $[0,1]$ and the three shares sum to one. Linearity splits the left side into $H_B+H_N$ with both terms nonnegative. This proves the claim. It also shows how to evaluate $H_N$ directly, by replacing the three numerators on the right by $\bar R,R_i,C_j$.
\end{proof}
For $\bar R>0$, the guarded table equals $\recon(N)\bar R/\max(\bar R,\kappa)$. Thus it preserves all margins when $\bar R\ge\kappa$. For $0<\bar R<\kappa$ the budget computed on that table is reduced by the same factor. The direct calculation with $R,C$ above stays exact. Under $B\mapsto cB$, $N\mapsto c^2N$, each gain denominator scales by $c^2$ if the stabilizer scales with it. With fixed $e,\kappa$, scale invariance is approximate away from both floors.

\section{Conditional Noise and the Direction Envelope}
\label{app:noise}
\subsection{Proof of Lemma 1}
\begin{proof}
Condition on $\F_{t-1}$, and fix a coordinate at $t\ge2$. Write $X=G_{t,ij}$, $b=B_{ij}$, $k=\omega_t K_{ij}$, and $p=P_{ij}$. The last three quantities are constants under the conditioning. Let $X'$ be an independent draw from the same conditional distribution. For $\phi(x)=\clip_{[-\tau,\tau]}(k(x-b))$, the conditional independent-copy identity and the Lipschitz constant $|k|$ give
\[
\Var(p+\phi(X)\mid\F_{t-1})
=\tfrac12\E[(\phi(X)-\phi(X'))^2\mid\F_{t-1}]
\le\tfrac12 k^2\E[(X-X')^2\mid\F_{t-1}]
=k^2\nu_{t,ij}.
\]
Also $\Var(\phi(X)\mid\F_{t-1})\le\E[\phi(X)^2\mid\F_{t-1}]\le\tau^2$. Take the smaller bound. The history term itself has zero conditional variance. The independent copy is a device in the proof; the algorithm never draws it.
\end{proof}
Summing coordinate variances controls the trace of the conditional covariance without assuming independent entries. For example, if an additional calibration condition $\ip{K^2}{\nu_t}_{\av}\le cH_N$ holds, the mean conditional coordinate variance is at most $c\omega_t^2 H_N$. The algorithm does not impose this condition. If past gradients are all zero and the next batch is a random sign, then $H_N=0$ while the innovation has positive variance. Conversely a deterministic gradient switch can produce nonzero stored residuals and zero fresh variance.

\paragraph{A cost of clipping.}
At a zero history with $k>0$, take a scalar innovation before clipping equal to $2\tau$ with probability $1/3$ and $-\tau$ otherwise. Its conditional mean is zero. Its conditional mean after clipping is $-\tau/3$. A sample-wise amplitude bound or a variance bound alone cannot establish descent. This is the bias issue that also arises in stochastic gradient clipping \citep{mai21a,koloskova23a}.

\subsection{Proof of Corollary 2}
\begin{proof}
At step one $\sqrt{\max(G_{1,ij}^2,\av G_1^2)+e}\ge |G_{1,ij}|$. At every later step $\widetilde N\ge0$ gives $|P_{ij}|\le1$. The absolute value of the clipped summand is bounded by $\tau$. Apply the triangle inequality coordinatewise. A weight-decay displacement $-\eta_t\lambda W_{t-1}$ lies outside this envelope.
\end{proof}

\section{Descent With a Predictable Historical Scale}
\label{app:descent}
We prove Proposition 1 for the actual two-channel update. Let $h_t=\nabla F(w_{t-1})$, and write $\|Z\|_{\mathsf L^2}=(\E\|Z\|_2^2)^{1/2}$ for a random vector. Assume the conditions of the proposition: $F$ is lower bounded and $L$-smooth, $\|G_t\|_\infty\le g_*$ almost surely, $\|G_t-h_t\|_{\mathsf L^2}\le\delta$, and steps are constant. Both clocks are fixed in $[0,1)$. We begin with $\lambda=0$ and bound each term that separates $U_t$ from a positively scaled gradient.

\subsection{The Historical Multiplier Has a Spectral Floor}
For $t\ge2$ let $\hist_t$ be diagonal with entries $(B_{ij}^2+\widetilde N_{ij}+e)^{-1/2}$ on a matrix and $(B_i^2+N_i+e)^{-1/2}$ on a vector. Thus $P=\hist_tB$. Let $q$ be the largest of $1$ and the smaller matrix dimensions across the optimized blocks. Then, pathwise,
\begin{equation}
\gamma I\preceq\hist_t\preceq e^{-1/2}I,\qquad
\|K\|_\infty\le e^{-1/2},\qquad
\gamma=[g_*^2(1+4\beta q)+e]^{-1/2}.
\label{eq:floor}
\end{equation}
Indeed, $B$ is a convex combination of past gradients; raw $M$ has a remaining weight on zero. Both are bounded entrywise by $g_*$. The corrected latent $N$ averages $\beta(G_s-M_{s-1})^2$, so $0\le N_{ij}\le4\beta g_*^2$. Each margin is therefore at most $4\beta g_*^2$. Moreover $R_i\le m\bar R$ and $C_j\le n\bar R$. For positive $\bar R$ these inequalities imply
$\widetilde N_{ij}\le\min(mC_j,nR_i)\le4\beta g_*^2\min(m,n)$; when $\bar R=0$ it vanishes. The dense fallback obeys the same estimate with $q=1$ locally. This proves the two bounds on $\hist_t$. Each component of $K^2$ is a convex combination of reciprocals of numbers at least $e$, proving the remaining bound. In particular the lower multiplier bound uses an upper bound on observed energy; a positive stabilizer by itself gives only the upper multiplier bound.

\subsection{Tracking the Moving Gradient}
The step envelope gives $\|w_s-w_{s-1}\|_2\le\eta D$ for $D=\sqrt{d}(1+\tau)$, including the first step. Set $p_{ts}=(1-\beta)\beta^{t-1-s}/(1-\beta^{t-1})$ for $1\le s<t$, with exponent zero interpreted as one. Then $B=\sum_{s<t}p_{ts}G_s$. Because the weights sum to one,
\[
\|B-h_t\|_{\mathsf L^2}
\le \sum_{s<t}p_{ts}\|G_s-h_s\|_{\mathsf L^2}
 +\sum_{s<t}p_{ts}\|h_s-h_t\|_{\mathsf L^2}
\le\delta+L\eta D\sum_{s<t}p_{ts}(t-s).
\]
The final weighted lag is the mean of a geometric random variable on $\{1,2,\ldots\}$, with success probability $1-\beta$, conditioned on a value at most $t-1$. It is at most $1/(1-\beta)$ (also valid for $\beta=0$). Hence $\|B-h_t\|_{\mathsf L^2}\le\delta+L\eta D/(1-\beta)$. This estimate allows biased inputs; it uses no cancellation of past oracle errors.

\subsection{Proof of Proposition 1}
\begin{proof}
Coordinatewise clipping fixes zero and is nonexpansive. Since $0<\omega_t\le1$, Equation~\eqref{eq:floor} and the tracking estimate imply
\begin{align}
\|U_t-\hist_t h_t\|_{\mathsf L^2}
&\le e^{-1/2}\|B-h_t\|_{\mathsf L^2}
  + e^{-1/2}\|G_t-B\|_{\mathsf L^2}\nonumber\\
&\le e^{-1/2}\{2\|B-h_t\|_{\mathsf L^2}+\delta\}
 \le e^{-1/2}\{2L\eta D/(1-\beta)+3\delta\}=:s .
\end{align}
Put $z_t=U_t-\hist_t h_t$. Young's inequality gives the pathwise descent estimate
\[
 h_t^\top U_t\ge\gamma\|h_t\|_2^2-\|h_t\|_2\|z_t\|_2
 \ge \tfrac{\gamma}{2}\|h_t\|_2^2-\tfrac{1}{2\gamma}\|z_t\|_2^2 .
\]
By smoothness, $F(w_t)\le F(w_{t-1})-\eta h_t^\top U_t+L\eta^2D^2/2$. Take expectations, sum from $t=2$ through $T$, use $\E F(w_T)\ge F_*$ and divide by $\gamma\eta(T-1)/2$. This yields
\[
\frac{1}{T-1}\sum_{t=2}^T\E\|\nabla F(w_{t-1})\|_2^2
\le \frac{2(\E F(w_1)-F_*)}{\gamma\eta(T-1)}
 +\frac{L\eta D^2}{\gamma}+\frac{s^2}{\gamma^2}.
\]
Starting at $w_1$ handles the special first update exactly. For a fixed initial point its gap is at most $F(w_0)-F_*+\eta D\|\nabla F(w_0)\|_2+L\eta^2D^2/2$. The bound is also the expected squared gradient at an independently and uniformly sampled iterate from $w_1,\ldots,w_{T-1}$. Substitute $\eta\asymp T^{-1/2}$ and $\delta^2=O(T^{-1/2})$ to obtain the stated decay.
\end{proof}

\paragraph{Nonzero decoupled decay.}
Let $\lambda>0$, $0<\eta\lambda\le1$ and suppose $\|w_0\|_2\le W$ for a deterministic $W\ge D/\lambda$. The update implies $\|w_t\|_2\le(1-\eta\lambda)W+\eta D\le W$ by induction. Use $D_\lambda=D+\lambda W$ for the displacement bound. In the tracking step replace $D$ by $D_\lambda$. The error of the full direction relative to $\hist_t h_t$ has $\mathsf L^2$ norm at most
\[
s_\lambda=e^{-1/2}\{2L\eta D_\lambda/(1-\beta)+3\delta\}+\lambda W .
\]
The same proof gives the displayed stationarity bound with $D_\lambda,s_\lambda$. This is a bound for \emph{the unregularized objective} and retains a shrinkage term. A scalar $\ell_2$ penalty inside the historical preconditioner would generally define a different recursion. Tighter parameter-dependent radii can be used whenever they are established independently.

\paragraph{Sample complexity and limitations.}
With $b$ independent unbiased gradients per step, bounded single-sample total variance $\sigma^2$ and the required input envelope, $\delta\le\sigma/\sqrt b$. Choosing $b\asymp\sqrt T$ spends $O(T^{3/2})$ individual gradient evaluations over $T$ steps. Thus the iteration rate in Proposition 1 is not an improved stochastic-oracle complexity result. A fixed error bound permits a nonvanishing term of order $\delta^2/e$ inside $s^2$. Sharper small-batch guarantees would require controlling how the mean of the clipped innovation aligns with the objective gradient over time. The finite-variance lemma alone does not provide this control.

\subsection{Fixed Batches Under Relative Oracle Error}
\label{app:relative}
A constant-batch regime can give exact stationarity if stochastic error vanishes with the gradient. Retain the bounded-input, smoothness and zero-decay conditions of Proposition 1 and replace the absolute error assumption by
\[
\E\|G_t-h_t\|_2^2\le \theta^2\,\E\|h_t\|_2^2 \quad(1\le t\le T).
\]
This is a relative error condition on the actual optimizer input. For an unbiased oracle it is a small relative variance condition of the kind motivated by interpolation \citep{vaswani2019}. Define $a_\beta=1+2/\sqrt{1-\beta}$, $\ell=L\eta D/(1-\beta)$, and $r=2a_\beta^2\theta^2/(e\gamma^2)$. If $r<1$, then, for $n_T=T-1$,
\begin{equation}
(1-r)\frac{1}{n_T}\sum_{t=2}^{T}\E\|h_t\|_2^2
\le\frac{2\Delta_1}{\gamma\eta n_T}+\frac{L\eta D^2}{\gamma}
   +\frac{8\ell^2}{e\gamma^2}+\frac{r}{n_T}\E\|h_1\|_2^2 .
\label{eq:relative}
\end{equation}
Thus $\eta\asymp T^{-1/2}$ gives $O(T^{-1/2})$ in squared stationarity with a fixed batch satisfying the relative error condition. The sufficient threshold is conservative; a tiny $e$ can make it restrictive even when training is well behaved.

\begin{proof}
For a time-indexed random vector let $\|Z_{i:j}\|_\Sigma^2=\sum_{t=i}^j \E\|Z_t\|_2^2$ and set $\epsilon_t=G_t-h_t$. By convexity,
\[
\sum_{t=2}^T\E\Big\|\sum_{s<t}p_{ts}\epsilon_s\Big\|_2^2
\le\sum_{s=1}^{T-1}\E\|\epsilon_s\|_2^2\sum_{t=s+1}^T p_{ts}
\le (1-\beta)^{-1}\|\epsilon_{1:T}\|_\Sigma^2 .
\]
The last bound follows from $p_{ts}\le\beta^{t-1-s}$. Let $B_t$ denote the historical $B$ used at step $t$. The gradient drift in $B_t-h_t$ is bounded pathwise by $\ell$, so
$\|(B-h)_{2:T}\|_\Sigma\le(1-\beta)^{-1/2}\|\epsilon_{1:T}\|_\Sigma+\sqrt{n_T}\ell$.
As in the preceding proof, $z_t=U_t-\hist_t h_t$ satisfies
\[
\|z_{2:T}\|_\Sigma\le e^{-1/2}
\bigl(a_\beta \theta\|h_{1:T}\|_\Sigma+2\sqrt{n_T}\ell\bigr).
\]
Squaring with $(u+v)^2\le2u^2+2v^2$ bounds the total error. Substitute it in the summed smooth descent inequality, split $\|h_{1:T}\|_\Sigma^2=\E\|h_1\|_2^2+\|h_{2:T}\|_\Sigma^2$, and move $r\|h_{2:T}\|_\Sigma^2$ to the left. Division by $n_T$ gives \eqref{eq:relative}.
\end{proof}

\section{Tensor Shapes and State Accounting}
\label{app:impl}
For vectors or scalars, keep a dense accumulator $s_t=\rho s_{t-1}+(1-\rho)\beta(G_t-M_{t-1})^2$. At $t\ge2$ set $N=s_{t-1}/(1-\rho^{t-1})$, $v=B^2+N$, and use
\[
P_i=B_i(v_i+e)^{-1/2},\qquad
K_i^2=\alpha/(\av v+e)+(1-\alpha)/(v_i+e).
\]
The first step, clipped innovation, and writeback otherwise agree with the matrix method. The budget becomes $\alpha\,\av v/(\av v+e)+(1-\alpha)\av[v/(v+e)]\le1$. For matrices, one dense pass after the first step can read $W,M,G$, accumulate the row and column sums of $M_t^2$ and $(G_t-M_{t-1})^2$, and write $W_t,M_t$. Reductions update the margins and prepare the scales for the next step. The initial pass additionally needs the global mean of $G_1^2$. Fused reductions, temporary buffers and mixed-precision master weights should be counted explicitly when comparing measured bytes; they do not enter the algebraic state-size identity.

\section{How the Assumptions Compare With Prior Guarantees}
\label{app:scope}
\paragraph{Refreshes, geometry, and sample access.}
The variance in Lemma 1 concerns a single update conditioned on optimizer state. A finite-sum method can control an estimation error over an entire epoch by revisiting components. MiG couples updates for acceleration, while dissipativity and estimate-sequence analyses give tools for studying SVRG-type recursions \citep{zhou18c,hu18b,kulunchakov19a}. Adaptive inner-loop lengths address the tuning burden of these recursions \citep{li20n}. Bregman-gradient and primal--dual methods extend the discussion to different objective geometries and nonsmooth finite sums \citep{dragomir21a,song21d}. Stability of recursive momentum is itself a question about sensitivity to the sampled data across iterations \citep{pan24e}. A variance bound at one history supplies none of the inter-iterate error recursion used in those results. Oracle lower bounds likewise distinguish ordinary stochastic gradients from oracles with additional smoothness or coupled queries \citep{arjevani2023}.

\paragraph{Changing the objective or progress measure.}
Proposition 1 measures the squared gradient of a smooth objective. Stochastic low-rank factorization can yield global convergence from random initialization under structural sampling conditions \citep{sa15}. Distributional convergence for stochastic momentum and Lyapunov analyses for nonsmooth momentum address other notions of progress \citep{can19a,mai20b}. Generalized smoothness and nonuniform smoothness can justify different analyses of preconditioning or steepest descent \citep{oikonomidis25a,vaswani26a}. In this paper smoothness enters twice, when converting step length to gradient drift and when upper-bounding the one-step change in $F$. A weaker hypothesis must replace both uses.

\paragraph{What adaptive step-size theorems assume.}
A stochastic Polyak step uses loss information in addition to a gradient \citep{loizou2021,orvieto2022decsps}. Stochastic line searches test proposed steps, with particularly favorable behavior in interpolation regimes \citep{vaswani2019,paquette2020}. Combinations of Polyak steps and line search, or explicit noise-adaptive acceleration, use further information to adjust the step size \citep{jiang2023adasps,vaswani22a}. Our rate fixes the step size across a run. Increasing the batch size can change computation and communication costs differently \citep{yu19c}. A noise scale measured in a dual norm can also depend on the geometry of a sign or spectral optimizer \citep{naganuma26a}. These distinctions motivate stating both the measured quantity and the cost in samples after Proposition 1.

\paragraph{Bounds under heavy tails.}
Tail-index measurements and multiplicative-noise models have motivated studying stochastic optimization beyond bounded inputs \citep{simsekli19a,hodgkinson21a}. High-probability rates under heavy tails require assumptions on moments and a suitable estimator \citep{li22q}. Clipping has been analyzed for adaptive norm methods and implemented with adaptive thresholds for language-model training \citep{chezhegov25a,wang26dg}; AdaGrad has also been studied directly under heavy-tailed noise \citep{liu26f}. The amplitude conclusion here survives even a very large input. Proposition 1 explicitly assumes a bounded input in order to lower-bound the historical multiplier. Outlier protection of an individual step does not remove this dependence from the proof.

\paragraph{Direction geometry and generalization.}
Adaptive methods can change saddle escape \citep{staib19a}; spectral and block-diagonal preconditioners use Hessian information or coordinate blocks to shape steps \citep{mendler-dunner20a,doikov24a}. No Hessian estimation is involved in the marginal budget identity. Likewise the implicit bias of Adam and the norm-constrained interpretation of AdamW concern trajectories and their limiting solutions \citep{cattaneo24a,xie24e}. The choice of decay can interact with training horizon and model size \citep{wang25b}. Bound~\eqref{eq:floor} addresses the local size of a multiplier and is insufficient to identify such a limiting solution.

\paragraph{Why a frozen-state variance check is only one diagnostic.}
Experiments with structured gradient covariance and with stochastic-gradient noise have found its effects sensitive to training regime \citep{noisegeometry,smith20a,sclocchi23a,vyas24a}. Positive--negative momentum deliberately alters gradient noise, and other work studies how momentum changes generalization \citep{xie21h,jelassi22a}. Even two updates with identical coordinate variances may have different cross-coordinate covariances, drift and test loss. For Marc, a frozen-state experiment estimates the population quantity in Lemma 1. Training curves on independent runs are required for claims about optimization quality.

\section{Additional Experimental Details and Extended Results}\label{app:experiments}

This appendix documents the complete training configurations, per-seed tables, systems benchmarks, sensitivity sweeps, and cross-optimizer transferability studies that support the main text. All language and vision models within each paired seed share identical parameter initialization, batch ordering, and held-out evaluation slices.

\subsection{Pythia-1B continued pretraining: per-seed endpoints and downstream evaluation}
Our continued-pretraining benchmark starts from the public Pythia-1B checkpoint (1,011,781,632 parameters) and trains for 5,099 updates at context length 512 with 8,192 predicted tokens per update (41.77M FineWeb-Edu tokens in total). Held-out perplexity is evaluated on the complete validation (3,488,785 tokens) and test (3,266,011 tokens) splits. Learning rates and weight decays were selected via a two-stage screen on a separate seed (seed~7), yielding $(\mathrm{LR},\mathrm{WD})=(10^{-5},0.02)$ for AdamW, Marc, 8-bit AdamW, and Adam-mini, and $(2.5\times10^{-6},0.06)$ for Lion. All runs use BF16 forward/backward computation, FP32 master parameters, and global gradient-norm clipping at $1.0$.

Table~\ref{tab:cpt-seeds} lists individual seed-33 and seed-44 endpoints in perplexity alongside memory and runtime accounting. Across both seeds, Marc matches fused AdamW to within $0.007$ validation perplexity and $0.006$ test perplexity while reducing peak allocated memory by $3.76$\,GiB and finishing slightly faster in pure training wall-clock time. By contrast, Adam-mini incurs a $+0.11$ perplexity penalty and Lion lags by $+0.31$ perplexity despite using essentially identical optimizer state ($\approx 4.0$\,B/param). Table~\ref{tab:pythia-downstream} evaluates the resulting checkpoints zero-shot across six standard benchmarks (two-seed means via \texttt{lm-eval}): Marc ($58.76\%$) matches AdamW ($58.78\%$) and Adam-mini ($58.78\%$), edges out 8-bit AdamW ($58.70\%$), and clearly outperforms Lion ($58.14\%$).

\begin{table}[!ht]
\centering\small
\caption{Pythia-1B continued pretraining endpoints by seed (full held-out perplexity $\downarrow$, persistent optimizer state in B/param, peak allocated VRAM in GiB, and pure training time in minutes).}
\label{tab:cpt-seeds}
\begin{tabular}{lrrrrrr}\toprule
Method & Seed & Val PPL$\downarrow$ & Test PPL$\downarrow$ & State (B/p) & Peak (GiB) & Train (min)\\\midrule
AdamW & 33 & 16.441 & 15.969 & 8.000 & 17.10 & 162.1\\
AdamW & 44 & 16.441 & 15.967 & 8.000 & 17.10 & 161.2\\
\textbf{Marc (Ours)} & 33 & 16.448 & 15.974 & 4.009 & 13.34 & 159.1\\
\textbf{Marc (Ours)} & 44 & 16.447 & 15.973 & 4.009 & 13.34 & 158.3\\
AdamW 8-bit & 33 & 16.447 & 15.975 & 2.032 & 11.48 & 161.3\\
AdamW 8-bit & 44 & 16.447 & 15.973 & 2.032 & 11.48 & 161.9\\
Adam-mini & 33 & 16.554 & 16.082 & 4.003 & 13.33 & 162.3\\
Adam-mini & 44 & 16.550 & 16.075 & 4.003 & 13.33 & 162.5\\
Lion & 33 & 16.749 & 16.262 & 4.000 & 13.33 & 164.0\\
Lion & 44 & 16.752 & 16.258 & 4.000 & 13.33 & 164.6\\
\bottomrule
\end{tabular}
\end{table}

\begin{table}[!ht]
\centering\small
\caption{Pythia-1B 0-shot downstream accuracy (\%, two-seed means) before (Base) and after continued pretraining.}
\label{tab:pythia-downstream}
\begin{tabular}{lrrrrrrr}\toprule
Method & ARC-E & HellaS. & LAMBADA & PIQA & SciQ & WinoG. & \textbf{Avg-6}$\uparrow$\\\midrule
Base (pre-CPT) & 49.24 & 47.11 & 55.93 & 69.48 & 75.90 & 52.80 & 58.41\\
AdamW & 50.42 & 47.01 & 55.86 & \textbf{70.62} & 76.10 & \textbf{52.68} & \textbf{58.78}\\
Adam-mini & 50.42 & 47.01 & \textbf{56.03} & 70.32 & \textbf{76.55} & 52.33 & \textbf{58.78}\\
\textbf{Marc (Ours)} & \textbf{50.48} & 47.06 & 55.78 & 70.38 & 76.20 & 52.64 & 58.76\\
AdamW 8-bit & 50.40 & \textbf{47.08} & 55.78 & 70.54 & 76.05 & 52.37 & 58.70\\
Lion & 50.36 & 46.44 & 54.61 & 70.10 & 76.50 & 50.83 & 58.14\\
\bottomrule
\end{tabular}
\end{table}

\subsection{225M WSD pretraining and Vision Transformer protocols}
\begin{figure}[!ht]
\centering
\includegraphics[width=0.95\linewidth]{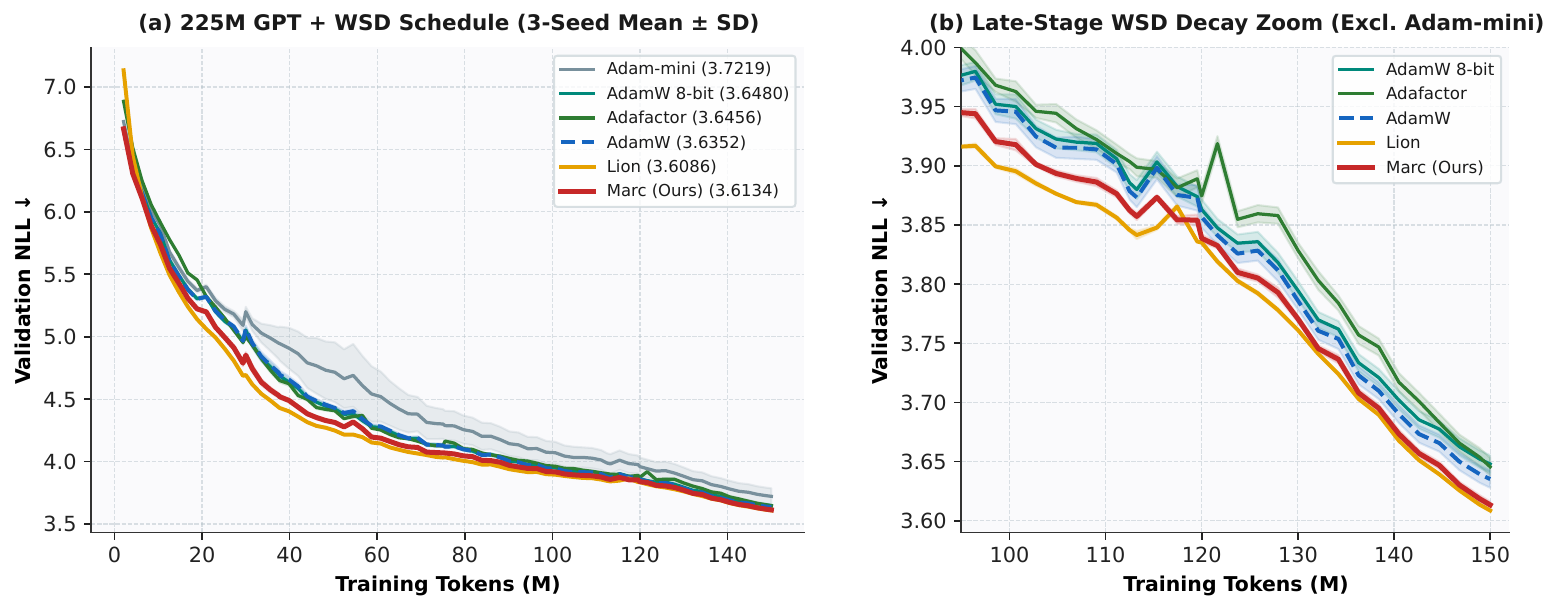}
\caption{225M GPT pretraining under a WSD schedule (150M tokens, three-seed mean $\pm$ SD). (a) Full validation NLL trajectories across six optimizers. (b) Late-stage decay zoom excluding Adam-mini; Marc consistently tracks below AdamW, Adafactor, and 8-bit AdamW.}
\label{fig:app-225m}
\end{figure}

To test Marc under modern Warmup--Stable--Decay (WSD) schedules, we train a 225M-parameter Pre-LN GPT model (20 layers, width 960, 12 attention heads, 16,384-token FineWeb-Edu BPE vocabulary) from scratch for 150M tokens across three seeds (22, 33, 44). The schedule uses a 3\% linear warmup, a 77\% constant plateau, and a 20\% linear decay down to 10\% of peak LR. Figure~\ref{fig:app-225m} displays the three-seed mean $\pm$ SD validation NLL trajectories: Marc tracks cleanly below AdamW, Adafactor, and 8-bit AdamW throughout both the plateau and the decay phase, while Adam-mini exhibits high cross-seed variance.

\begin{figure}[!ht]
\centering
\includegraphics[width=0.95\linewidth]{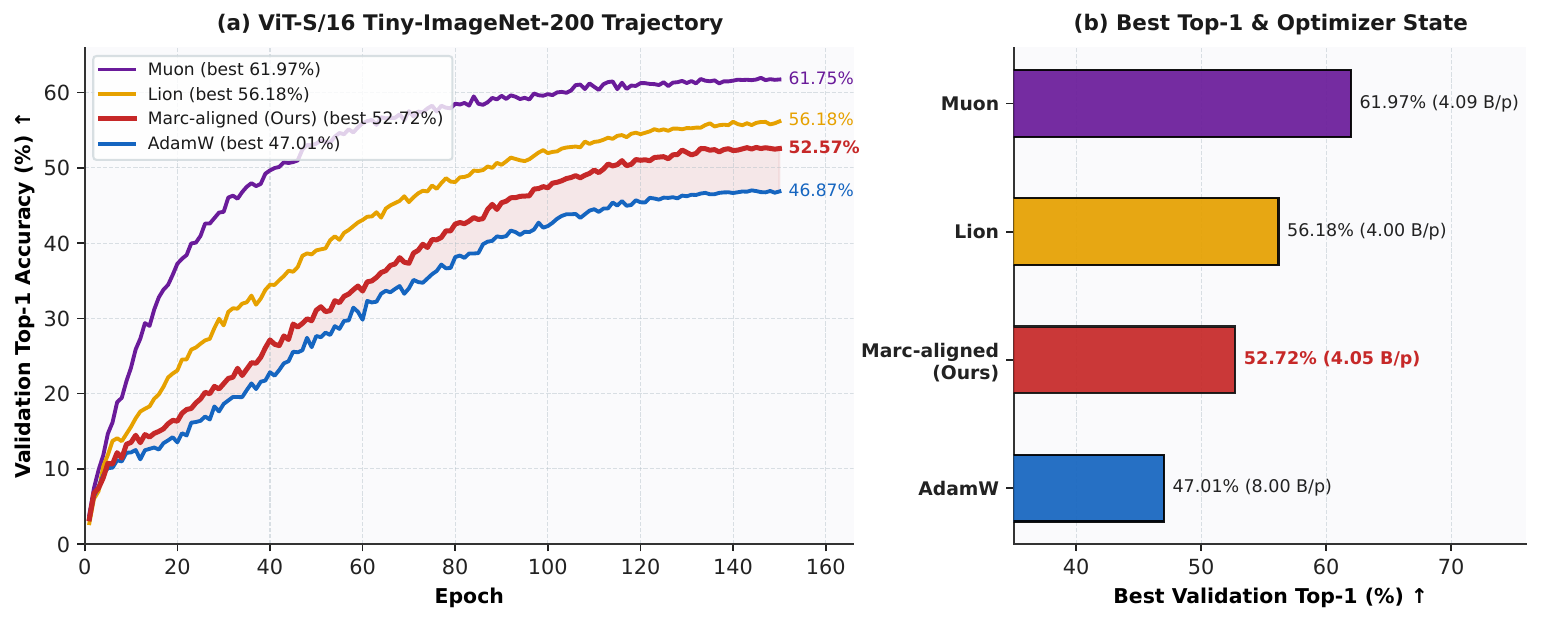}
\caption{ViT-S/16 on Tiny-ImageNet-200 ($224\times224$, 150 epochs). (a) Validation top-1 trajectories; Marc-aligned maintains a clear margin over AdamW throughout training ($+5.71$ pp best top-1). (b) Best top-1 accuracy and persistent optimizer state.}
\label{fig:app-vit16}
\end{figure}

For vision classification, we evaluate two scales from scratch using strong standard ViT regularization (RandAugment, Mixup, CutMix, label smoothing $0.1$, drop path $0.1$, 15-epoch warmup, cosine decay to $1\%$ peak LR over 150 epochs). On Tiny-ImageNet-200 ($224\times224$, 100k training / 10k validation images, 200 classes), ViT-S/16 (21.7M parameters, 12 blocks, width 384, 6 heads) shows a sustained $+5.71$-point advantage for Marc-aligned over AdamW across all 150 epochs (Figure~\ref{fig:app-vit16}). On CIFAR-100 ($32\times32$, 45k train / 5k val / 10k test), ViT-S/4 confirms this trend across three paired seeds (Table~\ref{tab:vit-seeds}): Marc improves over AdamW by $+3.90$ points under the shared recipe ($\mathrm{LR}=10^{-3}, \mathrm{WD}=0.05$) and reaches $62.70\pm2.04\%$ under the decay-aligned recipe ($\mathrm{WD}=0.09$), avoiding Lion's severe seed-44 collapse ($35.65\%$).

\begin{table}[!ht]
\centering\small
\caption{ViT-S/4 test top-1 accuracy (\%) on CIFAR-100 across three paired seeds.}
\label{tab:vit-seeds}
\begin{tabular}{lrrrrr}\toprule
Method & Seed 22 & Seed 33 & Seed 44 & Mean $\pm$ SD & State (B/p)\\\midrule
AdamW & 57.70 & 54.35 & 56.01 & 56.02 $\pm$ 1.68 & 8.00\\
\textbf{Marc-default} & 62.00 & 57.29 & 60.47 & 59.92 $\pm$ 2.40 & 4.05\\
Lion & 64.02 & \textbf{61.29} & 35.65 & 53.65 $\pm$ 15.65 & 4.00\\
\textbf{Marc-aligned} & \textbf{64.73} & 60.66 & \textbf{62.71} & \textbf{62.70 $\pm$ 2.04} & 4.05\\
\bottomrule
\end{tabular}
\end{table}

\subsection{Cross-scale implementation speed, memory capacity, and stress tests}
To isolate optimizer overhead without thermal or ordering bias, Table~\ref{tab:speed-all} benchmarks independent processes with rotated arm order (30 warmup + 200 steady-state steps) across 105M ($n=5$), 550M ($n=3$), and Pythia-1B ($n=5$). At 105M, kernel launch overhead slightly favors PyTorch's fused AdamW ($7.70$ vs.\ $10.38$\,ms), but as model size scales to 550M and 1B parameters, memory bandwidth dominates and Marc's half-size state gives its single-pass Triton kernel a decisive $2.18\times$--$2.49\times$ optimizer speedup over fused AdamW and a $20.6\times$ speedup over Muon, translating into higher end-to-end training throughput.

\begin{figure}[!ht]
\centering
\includegraphics[width=0.95\linewidth]{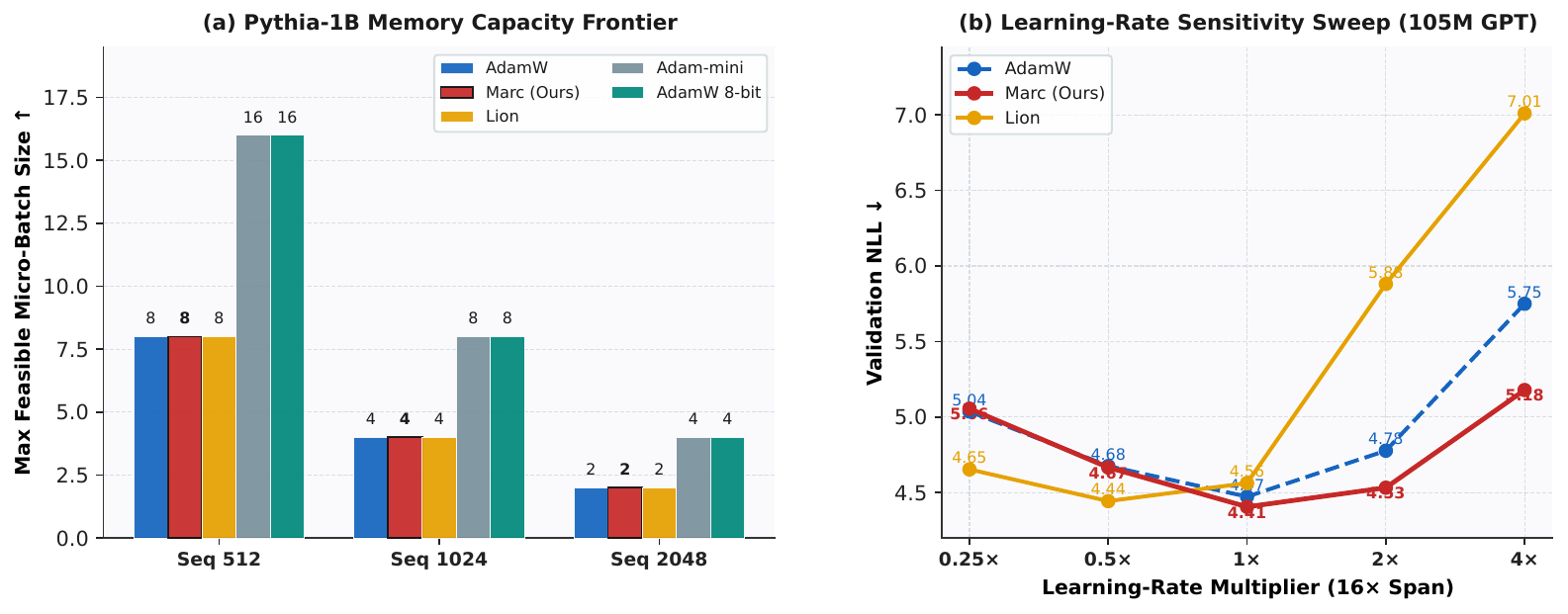}
\caption{(a) Pythia-1B memory capacity frontier: maximum feasible micro-batch size across context lengths 512, 1024, and 2048. (b) $16\times$ learning-rate sensitivity sweep ($0.25\times$ to $4\times$) on 105M GPT (50M tokens); Marc maintains markedly better high-LR stability than both AdamW ($5.18$ vs.\ $5.75$ NLL at $4\times$) and Lion ($7.01$).}
\label{fig:app-cap-lr}
\end{figure}

Figure~\ref{fig:app-cap-lr} complements these timings with two diagnostics: (a) a Pythia-1B memory capacity sweep measuring the largest feasible micro-batch size across context lengths 512, 1024, and 2048, and (b) a $16\times$ learning-rate sensitivity sweep ($0.25\times$ to $4\times$) on 105M GPT (50M tokens), where Marc degrades far more gracefully at aggressive learning rates ($5.18$ NLL at $4\times$) than either AdamW ($5.75$) or Lion ($7.01$). Table~\ref{tab:app-stress} collects our remaining controlled 105M diagnostics: high-LR component stress tests confirming that removing innovation clipping causes severe $4\times$-LR instability ($498.6$ vs.\ $169.1$ PPL), one-factor-at-a-time (OFAT) sweeps showing low sensitivity across $\alpha\in\{0.25,0.5,0.75\}$, $\rho\in\{0.99,0.999\}$, and $\tau\in\{1,2,4\}$, batch-size scaling checks ($4{,}096$ vs.\ $16{,}384$ tokens/step), and a 105M WSD comparison where Marc ($69.0$ PPL) outperforms both AdamW ($74.7$) and Lion ($80.7$).

\begin{table}[!ht]
\centering\small
\caption{Isolated implementation speed and memory benchmarks across model scales (independent processes, 200 steady-state steps after 30 warmup steps).}
\label{tab:speed-all}
\begin{tabular}{llrrrr}\toprule
Scale & Implementation & Opt.\ ms$\downarrow$ & Step ms$\downarrow$ & Tok/s$\uparrow$ & Peak GiB$\downarrow$\\\midrule
105M ($n=5$) & \textbf{Marc (1-pass Triton)} & 10.38 $\pm$ 0.17 & 132.2 & 61,952 & \textbf{5.29}\\
105M ($n=5$) & Marc (multi-pass) & 13.06 $\pm$ 0.60 & 134.9 & 60,731 & 5.30\\
105M ($n=5$) & Marc (PyTorch ref) & 46.75 $\pm$ 0.77 & 168.4 & 48,643 & 5.29\\
105M ($n=5$) & Fused AdamW & \textbf{7.70 $\pm$ 0.01} & \textbf{129.8} & \textbf{63,126} & 5.68\\\midrule
550M ($n=3$) & \textbf{Marc (1-pass Triton)} & \textbf{17.45 $\pm$ 0.17} & \textbf{896.0} & \textbf{9,143} & 7.69\\
550M ($n=3$) & Marc (multi-pass) & 22.95 $\pm$ 0.16 & 903.6 & 9,066 & 7.70\\
550M ($n=3$) & Marc (PyTorch ref) & 172.43 $\pm$ 2.04 & 1055.1 & 7,765 & \textbf{7.65}\\
550M ($n=3$) & Fused AdamW & 38.06 $\pm$ 0.08 & 911.1 & 8,991 & 9.80\\
550M ($n=3$) & Muon & 358.93 $\pm$ 0.05 & 1238.0 & 6,617 & 7.76\\\midrule
Pythia-1B ($n=5$) & \textbf{Marc (1-pass Triton)} & \textbf{27.16 $\pm$ 0.00} & \textbf{1483.0} & \textbf{5,524} & \textbf{13.95}\\
Pythia-1B ($n=5$) & Marc (multi-pass) & 38.38 $\pm$ 0.00 & 1492.8 & 5,488 & 14.01\\
Pythia-1B ($n=5$) & Marc (PyTorch ref) & 286.77 $\pm$ 1.06 & 1741.4 & 4,704 & 15.24\\
Pythia-1B ($n=5$) & Fused AdamW & 67.83 $\pm$ 0.06 & 1521.7 & 5,384 & 17.72\\
\bottomrule
\end{tabular}
\end{table}

\begin{table}[!ht]
\centering\small
\caption{Controlled 105M GPT (50M tokens) diagnostics: high-LR ablation stress test, OFAT hyperparameter sensitivity ($\alpha,\rho,\tau$), batch-size scaling, and WSD schedule comparison (validation PPL $\downarrow$).}
\label{tab:app-stress}
\begin{tabular}{llrr}\toprule
Study & Variant & Val NLL$\downarrow$ & Val PPL$\downarrow$\\\midrule
High-LR Stress ($1\times / 2\times / 4\times$) & \textbf{Marc (Full)} & 4.411 / 4.535 / 5.130 & 82.3 / 93.3 / 169.1\\
High-LR Stress ($1\times / 2\times / 4\times$) & Direct Total-Scale & 4.409 / 4.561 / 5.105 & 82.2 / 95.7 / 164.8\\
High-LR Stress ($1\times / 2\times / 4\times$) & No Clipping (51nc) & 4.417 / 4.733 / \textbf{6.212} & 82.9 / 113.6 / \textbf{498.6}\\\midrule
OFAT Hyperparameters & $\alpha=0.25$ / $0.75$ & 4.417 / 4.397 & 82.9 / 81.2\\
OFAT Hyperparameters & $\rho=0.99$ & 4.448 & 85.5\\
OFAT Hyperparameters & $\tau=1$ / $\tau=4$ & 4.429 / 4.399 & 83.8 / 81.4\\\midrule
Batch Size (tokens/step) & Marc ($4{,}096$ / $16{,}384$) & 4.355 / 4.623 & 77.9 / 101.8\\\midrule
105M WSD Schedule & \textbf{Marc} / AdamW / Lion & \textbf{4.235} / 4.313 / 4.391 & \textbf{69.0} / 74.7 / 80.7\\
\bottomrule
\end{tabular}
\end{table}

\subsection{Cross-optimizer transferability extensions}\label{app:extensions}
Finally, we examine whether Marc's core mechanism---retaining dense momentum while applying residual compression and bounded innovation clipping---transfers cleanly to other optimizer families. We test three concrete instantiations in a two-stage protocol (Stage~1: $1\times/2\times/4\times$ LR stability matrix on 105M GPT for 50M tokens; Stage~2: larger-scale verification on 550M GPT and Pythia-1B):
\begin{enumerate}
\item \textbf{Marc--Adam-mini} replaces Adam-mini's raw block-mean second moment with a block-mean residual accumulator plus clipped innovation at the exact same $4.004$\,B/param state. It lowers validation perplexity at every LR ($95.95\to85.40$ at $1\times$, $142.49\to99.99$ at $2\times$, and rescues the $4\times$ collapse from $524.47\to161.74$), and converges stably on 550M GPT ($87.7$ PPL at 50M tokens) where native Adam-mini diverged.
\item \textbf{Marc--Adafactor} applies row--column factorization to the prediction-error residual rather than raw squared gradients, cutting validation perplexity across all three LRs ($108.60\to88.93$, $86.52\to70.36$, $95.23\to69.92$) and eliminating Adafactor's $4\times$-LR degradation.
\item \textbf{Marc--Muon} replaces Muon's auxiliary AdamW optimizer on embeddings, norms, and output heads with Marc (\texttt{-aux}), optionally adding innovation clipping (\texttt{-clip}). It matches Muon at $1\times$ LR, improves upon Muon at $4\times$ LR ($49.22$ vs.\ $49.80$ PPL), and cuts total optimizer state by $11\%$ at 105M and by $16.9\%$ on Pythia-1B ($4.82\to4.00$\,B/param), saving $0.77$\,GiB VRAM and reducing optimizer latency from $755.6$ to $736.1$\,ms.
\end{enumerate}

\begin{figure}[!ht]
\centering
\includegraphics[width=\linewidth]{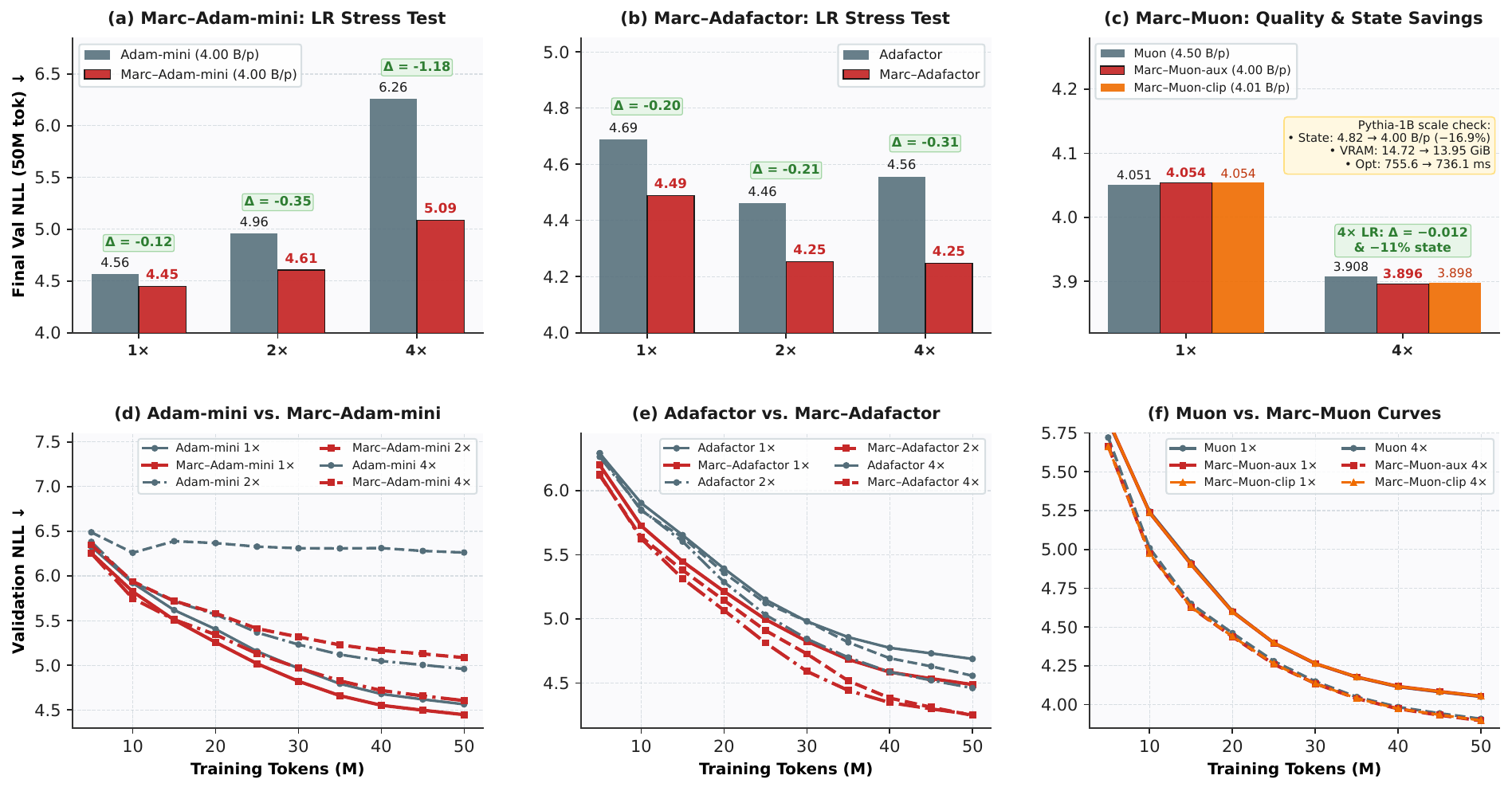}
\caption{Cross-optimizer transferability of the Marc mechanism across Adam-mini, Adafactor, and Muon (105M GPT, 50M tokens, plus Stage-2 Pythia-1B verification). Top row: final validation NLL across learning-rate multipliers. Bottom row: full 50M-token validation trajectories.}
\label{fig:app-ext}
\end{figure}

\begin{table}[!ht]
\centering\small
\caption{Cross-optimizer transferability summary (105M GPT, 50M tokens, validation PPL $\downarrow$, plus Stage-2 scale checks).}
\label{tab:app-ext}
\begin{tabular}{lrrrrl}\toprule
Method & $1\times$ PPL$\downarrow$ & $2\times$ PPL$\downarrow$ & $4\times$ PPL$\downarrow$ & State (B/p) & Stage-2 Scale Check\\\midrule
Adam-mini & 95.95 & 142.49 & 524.47 & 4.004 & 550M collapses (460.6 PPL)\\
\textbf{Marc--Adam-mini} & \textbf{85.40} & \textbf{99.99} & \textbf{161.74} & 4.004 & 550M stable (87.7 PPL at 50M tok)\\\midrule
Adafactor & 108.60 & 86.52 & 95.23 & 0.008 & Degrades at $4\times$ LR\\
\textbf{Marc--Adafactor} & \textbf{88.93} & \textbf{70.36} & \textbf{69.92} & 4.008 & Monotonic improvement at $4\times$ LR\\\midrule
Muon & \textbf{57.43} & -- & 49.80 & 4.496 & Pythia-1B: 4.82 B/p, 14.72 GiB, 755.6 ms\\
\textbf{Marc--Muon-aux} & 57.61 & -- & \textbf{49.22} & \textbf{4.004} & Pythia-1B: \textbf{4.00 B/p, 13.95 GiB, 736.1 ms}\\
\textbf{Marc--Muon-clip} & 57.62 & -- & 49.30 & 4.010 & Matches `-aux` at $4\times$ LR\\
\bottomrule
\end{tabular}
\end{table}

\end{document}